\documentclass[10pt,twocolumn,letterpaper]{article}

\usepackage[pagenumbers]{cvpr}

\usepackage{mathtools}
\usepackage{float}
\usepackage{colortbl}
\usepackage{multirow}
\usepackage{stfloats}
\usepackage{pgfplots}
\usepackage{tcolorbox}
\tcbuselibrary{skins}
\pgfplotsset{compat=1.18}

\definecolor{cvprblue}{rgb}{0.21,0.49,0.74}
\usepackage[pagebackref,breaklinks,colorlinks,allcolors=cvprblue]{hyperref}
\def\confName{CVPR}
\def\confYear{2027}

\title{Lost in Translation: Bridging What and Where in Reasoning Segmentation}

\author{
Fei-Ni Kuo$^{1*}$ \quad
Zheng-Lin Wu$^{1*}$ \quad
Jian-Yu Jiang-Lin$^{1}$ \quad
Ling Lo$^{2}$ \quad
Yung-Hsiang Chen$^{2}$ \\
Hong-Han Shuai$^{3}$ \quad
Ming-Syan Chen$^{1}$ \quad
Wen-Huang Cheng$^{1}$ \\[0.5em]
$^{1}$National Taiwan University \quad
$^{2}$National Tsing Hua University \\
$^{3}$National Yang Ming Chiao Tung University
}

\begin{document}
\twocolumn[{%
\renewcommand\twocolumn[1][]{#1}%
\maketitle
\begin{center}
  \centering
  \includegraphics[width=\textwidth]{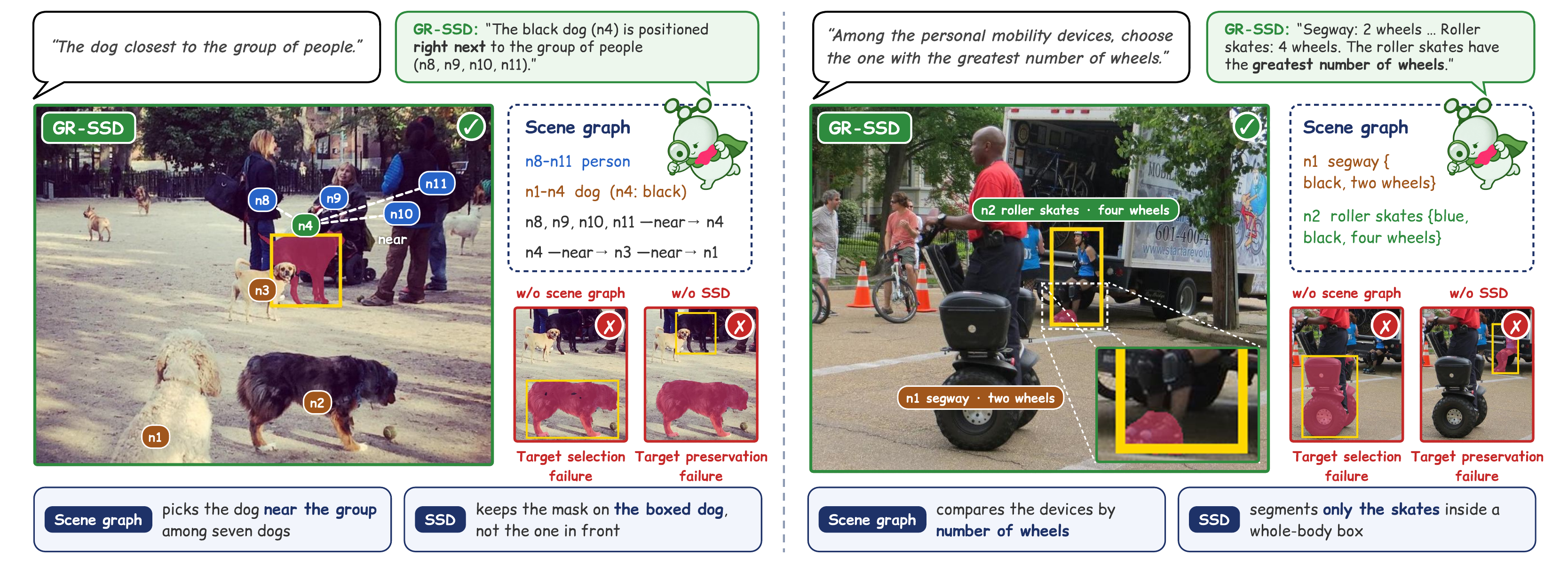}
\captionof{figure}{GR-SSD combines scene-graph-guided target selection with Semantic--Spatial Decoupling (SSD) to preserve target identity and granularity in the mask. Without the scene graph, the reasoner selects wrong targets; given the same predicted labels and boxes, SAM~3 (w/o SSD) segments a different dog (left) or the skates' wearer (right), whereas SSD keeps the intended targets despite imperfect boxes.}
  \label{fig:teaser}
\end{center}%
}]

{
\renewcommand{\thefootnote}{\fnsymbol{footnote}}
\footnotetext[1]{Equal contribution.}
}

\begin{abstract}
Recent reasoning segmentation methods combine multimodal large language models (MLLMs) with promptable segmenters. However, their reasoners often lack direct supervision for query-relevant attributes and relations, while their segmenters can be misled by imprecise box prompts into selecting a different instance or a larger object containing the target. We propose GR-SSD to ground target selection in explicit scene evidence and preserve target identity and granularity during segmentation. The reasoner constructs a query-conditioned scene graph of localized objects, attributes, and relations, then reasons over it to predict target description--box pairs. We jointly optimize graph generation and target prediction using graph rewards for object grounding, attribute discrimination, and relation correctness alongside target-prediction rewards. The Semantic--Spatial Decoupling (SSD) decoder initializes queries from target descriptions and uses box geometry only as soft spatial guidance, without encoding the boxed region as a visual exemplar. Experiments show that GR-SSD achieves state-of-the-art test gIoU of 77.1 on ReasonSeg and 59.5 on ReasonSeg-X. Under matched evaluation settings, it exceeds the best prior results by 9.4 points on ReasonSeg and 5.3 points on ReasonSeg-X compositional queries. Further analyses demonstrate the complementary benefits of scene-graph-guided reasoning and SSD.
\par\medskip
\noindent Project page: \url{https://johnny20tech.github.io/GR-SSD/}
\end{abstract}

\section{Introduction}
\label{sec:intro}

Beyond conventional instance segmentation, reasoning segmentation~\cite{lisa,segzero,visionreasoner} aims to identify and delineate objects or parts specified by complex natural-language queries that require reasoning beyond category recognition~\cite{star, mglmm}. Such capability enables intuitive visual interactions, such as ``selecting the handle of the suitcase closest to the door'' for robotic manipulation. Recent approaches address this challenge by combining multimodal large language models (MLLMs) with promptable segmentation models~\cite{sam,sam2}: the MLLM interprets the query to identify the intended target and produces a semantic description and a bounding box, which are then passed to the segmenter to generate a pixel-level mask~\cite{lisa,pixellm,self1e,anchorseg,segzero,dr2seg,visionreasoner,star}.

However, identifying the intended target does not necessarily imply precisely localizing it. While MLLMs can reason about complex semantic relationships, their predicted bounding boxes may be imprecise, enclosing neighboring objects or larger regions containing the target~\cite{mglmm, star}. It becomes problematic when the segmenter interprets a bounding box as more than a spatial cue~\cite{sam3i,setcon,anchorseg,dgseg}. For instance, SAM~3's box-exemplar prompting incorporates not only the box geometry but also the visual appearance of its enclosed region. Consequently, an imprecise box predicted by the MLLM may introduce visual cues that conflict with the inferred target description, causing the segmenter to select a different object or a larger enclosing region, as illustrated in the right panel of~\cref{fig:teaser}\footnote{Even when provided with the correct target description of ``roller skates,'' SAM~3~\cite{sam3} segments the wearer instead, as the predicted box also encompasses the person.}. The failure mode reveals a fundamental mismatch: spatial guidance meant to locate a target can instead override its semantic identity.

Conversely, the mismatch extends in the opposite direction: while spatial cues can override semantic decisions during segmentation, spatial outcomes alone reveal little about the reasoning that leads to those decisions. While fine-grained reasoning often requires comparing multiple candidates, associating attributes with specific instances, and resolving relationships among objects, these intermediate associations remain invisible in the segmentation outcome~\cite{star}. Although existing reasoning segmentation methods commonly optimize MLLMs using rewards derived from final localization~\cite{segzero,visionreasoner,drseg,star}, they provide limited direct feedback on the visual evidence underlying target selection. As illustrated in the left panel of \cref{fig:teaser}, incorrect associations can lead to selecting the wrong target. 

To address the two complementary challenges, we propose Graph-Guided Reasoning with Semantic–Spatial Decoupling (GR-SSD), a framework that grounds target selection in explicit visual evidence and preserves target identity during segmentation. GR-SSD first introduces a scene-graph-guided reasoner that organizes query-relevant objects, attributes, and relations into a structured representation, from which the MLLM infers target descriptions and bounding boxes. By making these intermediate associations explicit, we enable direct supervision of the reasoning process beyond final spatial outcomes. We therefore jointly optimize scene graph generation and target prediction using rewards for object grounding, attribute discrimination, and relational correctness, alongside target-prediction rewards.

Moreover, to prevent the inferred target from being lost during mask prediction, we introduce Semantic–Spatial Decoupling (SSD), which initializes segmentation queries from target descriptions while using bounding-box geometry as soft guidance for adaptive spatial search. Rather than treating the enclosed region as a fixed visual exemplar, SSD accommodates uncertainty in MLLM-predicted localization, allowing the segmenter to refine its spatial focus without losing the intended target. GR-SSD grounds target selection in explicit visual evidence and preserves the inferred target identity during mask prediction, enabling reliable reasoning segmentation even under imperfect localization. Our contributions are summarized as follows:
\begin{itemize}
    \item We introduce a scene-graph-guided reasoner that makes query-relevant visual evidence explicit, enabling direct supervision of object grounding, attribute discrimination, and relational correctness beyond final spatial outcomes.
    \item We propose Semantic–Spatial Decoupling (SSD), which separates semantic identity from spatial guidance to preserve the intended target during mask prediction, even under imprecise MLLM-generated localization.
    \item Our GR-SSD achieves state-of-the-art performance on ReasonSeg and ReasonSeg-X. Extensive ablations further demonstrate the complementary benefits of both components.
\end{itemize}

\section{Related Work}
\label{sec:related}

\noindent\textbf{Fine-Grained Reasoning Segmentation.}
Reasoning segmentation requires interpreting an implicit query
to identify and segment its intended target~\citep{lisa}.
A central question is how the target inferred by an MLLM is
represented for mask prediction.
Existing interfaces include learned segmentation
representations~\citep{lisa,self1e,himtok} and spatial cues for
promptable segmenters~\citep{read,sam4mllm}.
Recent reinforcement-learning methods further improve target
grounding through rewards based on localization and mask quality,
with different reward formulations and rollout
strategies~\citep{segzero,visionreasoner,drseg,dr2seg,star}.
Fine-grained queries place additional demands on scene
understanding: the target may be an object part~\citep{mglmm},
or an instance distinguished by attributes, relations, and
multiple interacting conditions.
ReasonSeg-X~\citep{star} makes these reasoning demands explicit
through comparative, relational, and compositional queries.
Successful segmentation therefore requires identifying the
precise target from scene evidence and translating that
semantic decision into the corresponding mask.
GR-SSD addresses this problem by expressing target-relevant
scene evidence as structured text and using the inferred target
description to guide mask prediction under imperfect
MLLM-generated localization.

\noindent\textbf{Scene Graphs for Visual Reasoning.}
Scene graphs explicitly encode objects, attributes, and relations~\citep{johnson2015image}, supporting structured reasoning for referring expression grounding~\citep{yang2020graph}.
For multimodal reasoning, CCoT~\citep{mitra2024ccot} uses generated scene graphs as textual context for answering visual queries, while LLaVA-SG~\citep{wang2025llava} incorporates learned graph representations into the model input.
Beyond their role as reasoning inputs, scene graphs also provide training supervision~\citep{herzig2023incorporating}, including spatial grounding rewards in SpatialThinker~\citep{batra2025spatialthinker}, graph-derived reasoning traces and graph-aligned reinforcement learning in SaGe~\citep{yang2026sage}, and preference pairs constructed from controlled graph perturbations in SceneAlign~\citep{wang2026scenealign}.
GR-SSD applies scene-graph reasoning and supervision to fine-grained reasoning segmentation, using a query-conditioned graph to organize evidence for distinguishing similar instances, identifying object parts, and resolving relational references.
From this evidence, the reasoner infers a target description that directly conditions mask prediction through SSD.

\noindent\textbf{Semantic and Spatial Guidance.}
Promptable segmenters use points and boxes to specify targets~\citep{sam,sam2}.
SAM~3~\citep{sam3} supports concept phrases and image exemplars,
with box exemplars encoding both geometry and enclosed visual content.
In reasoning segmentation, MLLM-predicted boxes may include neighboring
instances or enclosing objects, introducing cues that conflict with the
inferred target description.
Language-conditioned methods incorporate target semantics through
instruction adaptation in SAM3-I~\citep{sam3i} or natural-language
concepts for mask-set decoding in SetCon~\citep{setcon}.
The SAM~3 variant of DR$^2$Seg~\citep{dr2seg} pairs target descriptions
with boxes, while AnchorSeg~\citep{anchorseg} separates semantic and
spatial cues within latent queries.
DGSeg~\citep{dgseg} dynamically fuses predictions from separate
segmentation branches.
GR-SSD instead assigns the two cues distinct roles within a single
decoder: SSD forms its query from the inferred description and uses
box geometry only as soft spatial guidance, allowing the mask to
follow the reasoned target even when the box is approximate.

\section{Method}

\begin{figure*}[t]
    \centering

    \includegraphics[width=\textwidth]{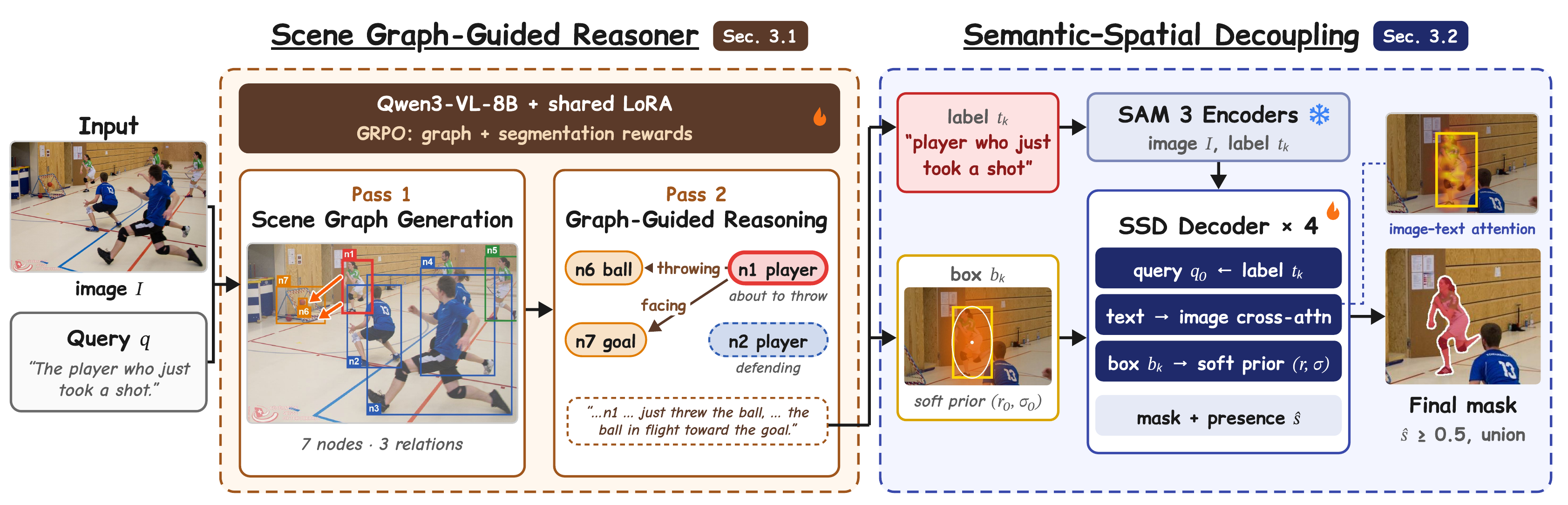}
\caption{\textbf{Overview of GR-SSD.} \textbf{Left:} The reasoner builds a query-conditioned scene graph (Pass~1) and infers label--box pairs $(t_k,b_k)$ from it (Pass~2); node $n_1$'s attributes and relations identify the player who just took a shot. \textbf{Right:} SSD initializes a query from $t_k$ and a soft search region from $b_k$, refining both over four layers; its image attention stays on the labeled player though the box also covers another.}
    \label{fig:gr_ssd}
\end{figure*}

Given an image $I$ and a reasoning query $q$, our goal is to
predict a pixel-level mask covering the targets implied by the query.
As illustrated in \cref{fig:gr_ssd}, GR-SSD consists of a
scene-graph-guided reasoner and an SSD module.
The reasoner (\cref{sec:stage1}) operates in two passes:
it first organizes query-relevant objects, attributes, and relations
into a scene graph, then reasons over this graph to predict a text
label $t_k$ and a bounding box $b_k$ for each target $k$.
SSD (\cref{sec:ssd}) decodes each label--box pair into a
target mask, using the label to specify the target semantics
and box geometry to provide soft spatial guidance.
The resulting masks are unioned to form the final prediction.
We present the training strategy for both components in
\cref{sec:training}.

\subsection{Scene-Graph-Guided Reasoner}
\label{sec:stage1}

Reasoning queries often require comparing candidate objects through
their attributes and relations.
Our reasoner makes this query-relevant evidence explicit as a scene
graph, then uses the graph to infer the targets for segmentation.
Both passes are performed by the same MLLM $\pi_\theta$.

\noindent\textbf{Scene graph generation.}
\label{sec:sg_generation}
The first pass generates a query-conditioned scene graph
$\mathcal{G} = (\mathcal{V}, \mathcal{A}, \mathcal{E})$,
where each node $v_i = (b_i^{G}, l_i^{G}) \in \mathcal{V}$
contains a bounding box $b_i^{G}$ and a free-form label $l_i^{G}$,
and $A_i \in \mathcal{A}$ is a possibly empty set of textual
attributes associated with $v_i$.
Each edge $(v_s, r, v_o) \in \mathcal{E}$ is a directed
(subject, predicate, object) triplet with a free-form predicate $r$.
For example, a node labeled ``handbag'' may have the attributes
$\{\text{``red''}, \text{``canvas''}\}$ and a ``hanging from''
relation to a node labeled ``chair''.

The graph represents candidate targets and the contextual entities
needed to interpret the query.
The model outputs the predicted graph $\hat{\mathcal{G}}$ as
structured text, with node identifiers linking relations to the
corresponding entities.

\noindent\textbf{Graph-guided target prediction.}
\label{sec:reasoning_seg}
In the second pass, the same MLLM receives the image $I$, query $q$,
and predicted graph $\hat{\mathcal{G}}$ through a segmentation prompt.
It uses the graph's attributes and relations to compare
candidate objects and identify the targets implied by the query.
The resulting answer
$y \sim \pi_\theta(\cdot \mid I, q, \hat{\mathcal{G}})$
specifies a set of target label--box pairs
$\{(t_k, b_k)\}_{k=1}^{K}$, where $t_k$ describes the inferred
target and $b_k$ gives its estimated location. Each predicted pair is passed to SSD together with the image,
$\hat{M}_k = \mathrm{SSD}(I, b_k, t_k)$.

We observe that the model often infers the intended target from
the query but fails to localize it when it is small, then reports
that no such object exists in the image.
We therefore allow it to output a single whole-image box paired
with a description of the inferred target when localization is
unreliable.
This fallback lets SSD search the entire image using the predicted
description.
Its reward adjustment is described in \cref{sec:reasoner_training}.

\subsection{Semantic--Spatial Decoupling}
\label{sec:ssd}
\label{sec:ssd_decoder}
SSD replaces box-exemplar prompting in SAM~3~\cite{sam3}
with a text-conditioned query and geometry-only spatial guidance.
We freeze SAM~3's image, text, and fusion encoders and train
a new query decoder, mask/presence heads, and a SAM~3-initialized
pixel decoder, totaling less than $1\%$ of the segmenter's parameters.
Box geometry initializes an adaptive search region and softly
corrects mask logits, without encoding the boxed region as
a visual exemplar.

\noindent\textbf{Text-conditioned query.}
For one target pair, we omit the target index and write its
description and box as $t$ and $b$.
The frozen SAM~3 encoders produce visual features $\mathbf{V}$
and text embeddings $\mathbf{T}$, which give the initial query
and the visual evidence:
\begin{equation}
  \mathbf{q}_0 =
  P_{\mathrm{text}}\!\left(\operatorname{Pool}(\mathbf{T})\right), \qquad
  \mathbf{F} = \operatorname{Fusion}(\mathbf{V}, \mathbf{T}).
  \label{eq:ssd_semantic}
\end{equation}
Here $\mathbf{T}$ consists of the text tokens and the CLS token
that SAM~3 appends for text-only prompting, $\operatorname{Pool}$ is
learned attention pooling over these tokens, with softmax-normalized scores initialized to give
uniform weights, and $P_{\mathrm{text}}$ is a learned projection.
Each pair receives exactly one query, and the fusion encoder is
prompted with the text alone.
Box-region appearance is excluded from both branches, while
the decoder retains access to the full image.

\noindent\textbf{Geometry-only spatial guidance.}
The box $b=(x_1,y_1,x_2,y_2)$ initializes a soft search region
with center $\mathbf{r}_0$ at the box center and scale
$\boldsymbol{\sigma}_0$ equal to half the box size.
At layer $\ell$, the current region
$(\mathbf{r}_{\ell},\boldsymbol{\sigma}_{\ell})$ guides the decoder
in two ways.
Its embedding
$\mathbf{g}_{\ell}=P_{\mathrm{geo}}([\mathbf{r}_{\ell};
\boldsymbol{\sigma}_{\ell}])$ is added to the query.
Following spatially modulated attention~\cite{smca} and relative
attention biases~\cite{plaindetr}, it also supplies a bias to the
image attention logits of head $h$ at each normalized image
location $\mathbf{p}$:
\begin{equation}
  B_{\ell,h}(\mathbf{p}) =
  -\frac{\alpha_{\ell,h}}{2}
  \sum_{d\in\{x,y\}}
  \left(\frac{p_d-r_{\ell,d}}{\sigma_{\ell,d}}\right)^2.
  \label{eq:ssd_bias}
\end{equation}
The bias favors locations near the current region through a
Gaussian spatial weighting.
The learned strength $\alpha_{\ell,h}>0$ controls this
preference for each layer and head; a small $\alpha_{\ell,h}$
nearly disables the bias.
Because the bias is finite, locations outside the region remain
accessible to the decoder.

\noindent\textbf{Adaptive search.}
Each decoding layer first lets the query attend to the text tokens
and then to the image features under the geometric bias:
\begin{equation}
  \begin{aligned}
    \tilde{\mathbf{q}}_{\ell}
    &= \mathrm{CrossAttn}\big(
      \mathbf{q}_{\ell}+\mathbf{g}_{\ell},\,\mathbf{T}\big), \\
    \mathbf{q}_{\ell+1}
    &= \mathrm{FFN}\big(
      \mathrm{CrossAttn}(
        \tilde{\mathbf{q}}_{\ell},\,\mathbf{F};\,B_{\ell})\big).
  \end{aligned}
  \label{eq:ssd_decode}
\end{equation}
Here $\mathrm{CrossAttn}(\mathbf{x},\mathbf{Y};B)$ lets
$\mathbf{x}$ attend to $\mathbf{Y}$ with $B$ added to its attention
logits; residual connections and layer normalization are omitted
for brevity.
The text--image attention order follows SAM~3's decoder, and the
output projection of the text cross-attention is zero-initialized.
A small head predicts bounded offsets from $\mathbf{q}_{\ell+1}$
to move the search center and enlarge or shrink its scale.
Thus, the search region is revised as the query gathers evidence
from the image.
The exact update rule is given in \cref{sec:supp_ssd_arch}.

\noindent\textbf{Mask and presence prediction.}
After $L=4$ layers, the final query $\mathbf{q}_L$ predicts
a mask logit $z(\mathbf{u})$ at each pixel $\mathbf{u}$ and
a presence score $\widehat{s}$:
\begin{equation}
  \medmuskip=2mu \thickmuskip=3mu
  \begin{aligned}
    z(\mathbf{u}) &=
      P_{\mathrm{mask}}(\mathbf{q}_L)^{\top}
      \mathbf{E}_{\mathrm{pix}}(\mathbf{u})
      + P_{\mathrm{rel}}(\mathbf{q}_L)^{\top}
      \boldsymbol{\phi}_{b}(\mathbf{u}), \\
    \widehat{M}(\mathbf{u}) &=
      \operatorname{sigmoid}\!\left(z(\mathbf{u})\right), \quad
    \widehat{s} =
      \operatorname{sigmoid}\!\left(P_{\mathrm{pres}}(\mathbf{q}_L)\right).
  \end{aligned}
  \label{eq:ssd_prediction}
\end{equation}
Each $P$ is a learned projection.
The first logit term compares the query with the pixel embeddings
$\mathbf{E}_{\mathrm{pix}}(\mathbf{u})$ from SSD's pixel decoder.
The second is a geometry-based correction:
$\boldsymbol{\phi}_{b}(\mathbf{u})$ contains seven features describing
signed and absolute offsets from the input box center in box units,
and log-distances outside the box.
The query predicts their weights through
$P_{\mathrm{rel}}(\mathbf{q}_L)$, which is zero-initialized.
This correction adjusts the logits softly, allowing the mask to
extend beyond the box and cover several instances.

The presence score estimates whether the described target is
present at the given location.
At inference, a pair with $\widehat{s}<0.5$ yields an empty mask;
the masks of the remaining pairs are unioned into the final output.

\subsection{Training Strategy}
\label{sec:training}

SSD and the reasoner are trained separately.
The reasoner's graph-generation and target-prediction passes
are jointly optimized with Group Relative Policy Optimization (GRPO)~\cite{grpo}.
During reasoner training, SSD remains frozen and decodes
predicted label--box pairs into masks for computing
target-prediction rewards.

\subsubsection{SSD Training}
\label{sec:ssd_training}
\noindent\textbf{Data and augmentation.}
SSD is trained on HMPL-Instruct~\cite{sam3i}, which pairs COCO images~\cite{coco}
and PACO-LVIS~\cite{paco, lvis} object and part annotations with descriptions,
one or more boxes, and target masks.
Training includes clean boxes, synthetic noisy boxes, and
MLLM-predicted boxes to expose SSD to imperfect localization.
To learn to reject incompatible label--box pairs, we introduce
wrong-text negatives by pairing a box with another target's
description in the same image and supervising only the presence
score.
Additional referring-expression, panoptic, and synthetic data
broaden the semantic coverage.
Some labels are rewritten as relational phrases or role nouns
to match the descriptions produced by the reasoner.

\noindent\textbf{Distillation from frozen SAM~3.}
We complement binary ground-truth supervision with soft teacher
masks from frozen SAM~3 on SSD's pixel-embedding grid.
These soft targets provide graded supervision for training the
new decoder.
For samples eligible for distillation, we construct two sets of
teacher masks using text-and-box prompting and text-only prompting.
Text-only predictions are filtered by their overlap with the
input boxes.
We select the teacher set whose union has the higher IoU with
the ground-truth mask and use its soft masks for distillation
only when this IoU meets a minimum quality threshold.

\noindent\textbf{Training objective.}
The SSD loss combines mask, presence, consistency, and
distillation terms:
\begin{equation}
  \begin{aligned}
    \mathcal{L}_{\mathrm{SSD}} ={}&
      \mathcal{L}_{\mathrm{mask}}
      + \lambda_{\mathrm{pres}}\mathcal{L}_{\mathrm{pres}} \\
      &+ \lambda_{\mathrm{cons}}\mathcal{L}_{\mathrm{cons}}
      + \lambda_{\mathrm{KD}}\mathcal{L}_{\mathrm{KD}},
  \end{aligned}
  \label{eq:ssd_loss}
\end{equation}
where $\lambda_{\mathrm{pres}}$, $\lambda_{\mathrm{cons}}$,
and $\lambda_{\mathrm{KD}}$ are loss weights. 
$\mathcal{L}_{\mathrm{mask}}$ combines Dice and focal losses
on the soft union of the predicted masks, and
$\mathcal{L}_{\mathrm{pres}}$ is binary cross-entropy on the
presence score.
The consistency term $\mathcal{L}_{\mathrm{cons}}$ is a
smooth-$\ell_1$ loss between predictions obtained with two box
variants of the same target.
The distillation term $\mathcal{L}_{\mathrm{KD}}$ combines
binary cross-entropy and Dice losses against the selected
soft teacher masks.
The supplementary material details the data mixture and
augmentation rules (\cref{sec:supp_ssd_data}), teacher construction, selection, and loss weights (\cref{sec:supp_ssd_loss}), and optimization settings and results across three training seeds (\cref{sec:supp_ssd_opt}).

\subsubsection{Reasoner Training}
\label{sec:reasoner_training}

\noindent\textbf{Rollout collection.}
For each image--query pair $(I,q)$, the rollout policy
$\pi_{\theta_{\mathrm{old}}}$ samples $n_G$ graphs
$\mathcal{G}_i\sim\pi_{\theta_{\mathrm{old}}}(\cdot\mid I,q)$
and $n_y$ answers
$y_i\sim\pi_{\theta_{\mathrm{old}}}
(\cdot\mid I,q,\hat{\mathcal{G}})$.
All answers share the graph $\hat{\mathcal{G}}$ decoded greedily
by the same policy, fixing their scene evidence within the query.

\noindent\textbf{Scene graph reward.}
To supervise query-conditioned scene graph generation, we construct
a reference graph
$\mathcal{G}^*=(\mathcal{V}^*,\mathcal{A}^*,\mathcal{E}^*)$
for each training query.
Hungarian matching~\cite{hungarian} $\phi$ associates predicted
nodes with reference nodes $v_j^*=(b_j^{G,*},l_j^{G,*})$
by box IoU.
With component weights $\tilde{w}_k$, the graph reward combines
grounding, attribute, discrimination, and relation scores indexed by
$\mathcal{K}=\{\mathrm{node},\mathrm{attr},\mathrm{disc},\mathrm{edge}\}$:
\begin{equation}
  R_G =
  \begin{cases}
    -1, & \text{if parsing fails,} \\
    \max(-1,\, S), & \text{otherwise,}
  \end{cases}
\end{equation}
where $S=\sum_{k\in\mathcal{K}}\tilde{w}_kR_k
+R_{\mathrm{bonus}}-P$.
The grounding reward $R_{\mathrm{node}}$ is a weighted average
of IoU-based soft localization scores $\rho_j$ for reference
nodes under the matching $\phi$, with greater weight on target nodes.

A frozen text-only judge (Qwen3.5-2B~\cite{qwen3.5}) provides
the probability $J(p,h)$ that $p$ entails $h$ for attributes
and relations.
For nodes matched at IoU $\geq0.5$, a reference attribute
$a\in A_j^*$ is recovered when $J(A_{\phi(j)},a)\geq0.5$.
$R_{\mathrm{attr}}$ is the fraction of the matched nodes'
reference attributes that are recovered;
$R_{\mathrm{disc}}$ computes this fraction over attributes that
distinguish a node from a distractor in $\mathcal{G}^*$, counting
an attribute only if it is not also stated on the distractor.

For a reference edge $e^*=(v_s^*,r^*,v_o^*)$ whose endpoints
are matched at IoU $\geq0.3$, $h(e^*)$ is the maximum of
$\min(\rho_s,\rho_o)[c+(1-c)J(r,r^*)]$
over predicted edges between the two matched nodes in either order,
with both relations phrased over the same endpoints so that
a reversed relation does not count;
missing matches or edges score zero.
We use
$R_{\mathrm{edge}}=|\mathcal{E}^*|^{-1}
\sum_{e^*\in\mathcal{E}^*}h(e^*)$
and a capped bonus
$R_{\mathrm{bonus}}=\beta\min(H,\sum_{e^*\in\mathcal{E}^*}h(e^*))$,
with $c=0.3$, $\beta=0.1$, and $H=3$,
to encourage relation prediction.
$P$ sums capped penalties for contradictions to $\mathcal{G}^*$,
duplicate or unmatched nodes, unmatched or dangling edges,
answer leakage, and excessive graph length.

\noindent\textbf{Target prediction rewards.}
For target prediction, we adopt StAR's~\cite{star}
mask-IoU discretization.
$R_{\mathrm{mask}}$ sums six-level discretized IoUs of
Hungarian-matched SSD and ground-truth masks,
normalized by $D=\max(N,N^*)$ for predicted and ground-truth
instance counts $N$ and $N^*$.
For the whole-image fallback (\cref{sec:reasoning_seg}),
we scale this reward by $\gamma=0.8$ to encourage direct localization.

To distinguish localization errors from description errors,
we also reward boxes and labels separately.
With Hungarian matching $\pi_b$ on box IoU,
$R_{\mathrm{box}}$ is the sum of matched IoUs divided by $D$, and
\begin{equation}
  R_{\mathrm{label}}
  =\frac{1}{D}\sum_{(k,j)\in\pi_b}
    \mathrm{IoU}(\tilde{M}_{kj},M_j^*),
  \label{eq:label_reward}
\end{equation}
where $\tilde{M}_{kj}=\mathrm{SSD}(I,b_j^*,t_k)$ uses the
predicted label $t_k$ and the tight ground-truth box $b_j^*$
of $M_j^*$, evaluating label utility under reference localization.

\noindent\textbf{Joint optimization with GRPO.}
For each query, we rescale $R_{\mathrm{mask}}$ to $[0,1]$
and standardize each accuracy component
$a\in\{\mathrm{mask},\mathrm{box},\mathrm{label}\}$
over all $n_y$ answer rollouts, yielding $Z_{i,a}$;
near-tied components are set to zero.
We then add format and non-repetition scores:
\begin{equation}
  \begin{aligned}
    R_{\mathrm{seg},i}={}&
    R_{\mathrm{fmt},i}+R_{\mathrm{rep},i}+Z_{i,\mathrm{mask}} \\
    &+w_{\mathrm{box}}Z_{i,\mathrm{box}}
    +w_{\mathrm{label}}Z_{i,\mathrm{label}},
  \end{aligned}
  \label{eq:segmentation_reward}
\end{equation}
with $(w_{\mathrm{box}},w_{\mathrm{label}})=(0.25,0.75)$.
Under rollout-expanded selective-tuning (REST)~\cite{star},
we retain the $m/2$ highest- and $m/2$ lowest-reward rollouts
separately from each query's graph and answer groups,
ranked by $R_G$ and $R_{\mathrm{seg}}$, respectively.
Rewards are then standardized within each retained group
to obtain $A_i^G$ and $A_i^{\mathrm{seg}}$.
The shared policy maximizes
\begin{equation}
  \mathcal{J}(\theta)
  =\mathcal{J}_{\mathrm{GRPO}}^G(\theta)
  +\mathcal{J}_{\mathrm{GRPO}}^{\mathrm{seg}}(\theta),
  \label{eq:reasoner_objective}
\end{equation}
where the two clipped GRPO objectives use
$A_i^G$ and $A_i^{\mathrm{seg}}$, respectively
($\epsilon_{\mathrm{clip}}=0.2$, no KL penalty),
each averaged over its retained rollouts,
and both are optimized in the same step.
Reference-graph construction is detailed in \cref{sec:supp_graph}, and node grounding, component normalization, and
group advantages in \cref{sec:reward_details}.

\begin{table}[t]
\centering

\caption{Comparison on ReasonSeg, grouped by the treatment of ambiguous pixels in public evaluation code. Best results within each group are in bold.}
\label{tab:reasonseg}
\footnotesize
\setlength{\tabcolsep}{3pt}
\newcommand{\venue}[2]{{\scriptsize\textcolor{gray}{\textit{#1'#2}}}}
\resizebox{\linewidth}{!}{%
\begin{tabular}{lllrrrr}
\toprule
\multirow{2}{*}{Method} & \multirow{2}{*}{Venue} & \multirow{2}{*}{Base LLM}
 & \multicolumn{2}{c}{val} & \multicolumn{2}{c}{test} \\
\cmidrule(lr){4-5}\cmidrule(lr){6-7}
 & & & gIoU & cIoU & gIoU & cIoU \\
\midrule
\multicolumn{7}{l}{\textit{Unverified}} \\
SetCon~\cite{setcon}                 & \venue{NeurIPS}{26} & Qwen3-VL-8B & --   & 70.6 & --   & 70.5 \\
Seg-ReSearch~\cite{segresearch}      & \venue{ICML}{26}    & Qwen3-VL-8B & 73.3 & 72.2 & 67.4 & 59.0 \\
\midrule
\multicolumn{7}{l}{\textit{Ambiguous pixels treated as foreground target}} \\
Seg-Zero~\cite{segzero}              & \venue{arXiv}{25}   & Qwen2.5-VL-7B  & 62.6 & 62.0 & 57.5 & 52.0 \\
VisionReasoner~\cite{visionreasoner} & \venue{ICLR}{26}    & Qwen2.5-VL-7B  & 66.3 & --   & 63.6 & --   \\
HiMTok~\cite{himtok}                 & \venue{ICCV}{25}    & InternVL2.5-8B & 60.7 & \textbf{67.0} & 60.8 & 66.2 \\
Dr.~Seg~\cite{drseg}                 & \venue{CVPR}{26}    & Qwen2.5-VL-7B  & 67.8 & --   & 65.6 & --   \\
DR$^{2}$Seg~\cite{dr2seg}            & \venue{ICML}{26}    & Qwen2.5-VL-7B  & 68.5 & 65.8 & 66.1 & 63.6 \\
DGSeg~\cite{dgseg}                   & \venue{ECCV}{26}    & Qwen2.5-VL-7B  & 69.6 & 65.5 & 67.3 & 63.6 \\
StAR~\cite{star}                     & \venue{ECCV}{26}    & Qwen3-VL-8B    & --   & --   & 70.6 & 63.8 \\

\rowcolor{gray!15}
\textbf{Ours}                        &                     & Qwen3-VL-8B    & \textbf{74.0} & 65.5 & \textbf{72.8} & \textbf{67.9} \\
\midrule
\multicolumn{7}{l}{\textit{Ambiguous pixels excluded (official)}} \\
LISA~\cite{lisa}                     & \venue{CVPR}{24}    & LLaVA-1.5-13B & 65.0 & 72.9 & 61.3 & 62.2 \\
SELF1E~\cite{self1e}                 & \venue{CVPR}{26}    & InternVL3-8B  & 65.9 & 69.7 & 65.7 & 67.0 \\
AnchorSeg~\cite{anchorseg}           & \venue{ACL}{26}     & LLaVA-1.5-13B & 67.9 & 73.0 & 67.7 & 68.1 \\

\rowcolor{gray!15}
\textbf{Ours}                        &                     & Qwen3-VL-8B   & \textbf{78.8} & \textbf{74.3} & \textbf{77.1} & \textbf{73.6} \\
\bottomrule
\end{tabular}%
}
\end{table}

\begin{figure}[!t]
    \centering
    \includegraphics[width=0.95\linewidth]{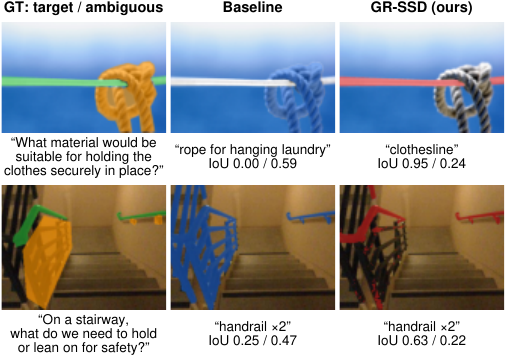}
    \caption{Counting ambiguous pixels as target reverses the ranking of GR-SSD and the baseline (Qwen3-VL-8B + SAM~3). Ground truth: target green, ambiguous region orange; baseline blue, GR-SSD red, with labels and IoU (ambiguous excluded / counted).}
    \label{fig:disc_ignore}
\end{figure}

\begin{table*}[!t]
    \centering
    \caption{Comparison on ReasonSeg-X.
    Best results in each column are in bold and second best are underlined.}
    \label{tab:reasonsegx}
    \small
    \setlength{\tabcolsep}{3pt}
    \newcommand{\venue}[2]{{\scriptsize\textcolor{gray}{\textit{#1'#2}}}}
    \resizebox{\textwidth}{!}{
    \begin{tabular}{l l l | cc | cc | cc | cc | cc | cc}
        \toprule
        \multirow{3}{*}{\textbf{Method}} & \multirow{3}{*}{\textbf{Venue}} & \multirow{3}{*}{\textbf{Base Model}}
        & \multicolumn{2}{c|}{\textbf{val}} & \multicolumn{10}{c}{\textbf{test}} \\
        \cmidrule(lr){4-5} \cmidrule(lr){6-15}
        & & & \multicolumn{2}{c|}{Overall} & \multicolumn{2}{c|}{Overall}
          & \multicolumn{2}{c|}{Commonsense} & \multicolumn{2}{c|}{Comparative / Relational}
          & \multicolumn{2}{c|}{Function / Purpose} & \multicolumn{2}{c}{Compositional} \\
        & & & gIoU & cIoU & gIoU & cIoU & gIoU & cIoU & gIoU & cIoU & gIoU & cIoU & gIoU & cIoU \\
        \midrule
        LISA~\cite{lisa}                     & \venue{CVPR}{24} & Llama2-13B     & 23.8 & 24.3 & 25.1 & 26.0 & 28.2 & 29.2 & 26.8 & 25.8 & 27.9 & 30.6 & 13.8 & 16.8 \\
        VisionReasoner~\cite{visionreasoner} & \venue{ICLR}{26} & Qwen2.5-VL-7B  & 44.1 & 37.6 & 42.2 & 33.8 & 50.7 & 39.0 & 39.4 & 31.1 & 50.1 & 45.1 & 24.5 & 23.8 \\
        SAM~3 Agent~\cite{sam3}              & \venue{ICLR}{26} & Qwen2.5-VL-7B  & 34.1 & 28.0 & 34.4 & 29.5 & 37.7 & 31.8 & 35.3 & 26.0 & 41.7 & 37.9 & 17.9 & 21.9 \\
        SAM~3 Agent~\cite{sam3}              & \venue{ICLR}{26} & Qwen3-VL-8B    & 45.9 & 37.7 & 42.3 & 39.7 & 48.4 & 45.1 & 40.5 & 40.8 & 50.6 & 43.6 & 25.8 & 26.0 \\
        DR$^{2}$Seg~\cite{dr2seg}            & \venue{ICML}{26} & Qwen2.5-VL-7B  & 46.8 & 43.1 & 45.2 & 36.6 & 55.9 & 47.3 & 43.9 & 34.1 & 52.1 & 40.9 & 23.7 & 25.7 \\
        StAR~\cite{star}                     & \venue{ECCV}{26} & Qwen2.5-VL-7B  & 50.5 & 48.0 & 49.2 & 43.6 & 60.2 & 52.4 & 45.7 & 40.4 & 58.2 & 52.2 & 28.0 & 28.8 \\
        StAR~\cite{star}                     & \venue{ECCV}{26} & Qwen3-VL-8B    & \underline{60.8} & \underline{57.2} & \underline{57.9} & \underline{50.1} & \underline{66.2} & \underline{60.3} & \underline{54.4} & \textbf{45.0} & \textbf{69.1} & \underline{55.9} & \underline{37.0} & \textbf{41.4} \\
        \midrule
        \rowcolor{gray!15}
        \textbf{Ours} & & \textbf{Qwen3-VL-8B} & \textbf{62.5} & \textbf{59.5} & \textbf{59.5} & \textbf{50.8} & \textbf{67.4} & \textbf{65.0} & \textbf{55.9} & \underline{44.7} & \underline{68.7} & \textbf{58.0} & \textbf{42.3} & \underline{40.3} \\
        \bottomrule
    \end{tabular}
    }
\end{table*}
\section{Experiments}
\label{sec:experiments}

\subsection{Experimental Setup}
\label{sec:setup}

Our reasoner uses Qwen3-VL-8B~\cite{qwen3vl} initialized from
StAR's Stage~1 model~\cite{star}, and SSD builds on SAM~3~\cite{sam3}.
Detailed implementation and training settings are provided in \cref{sec:supp_ssd,sec:supp_reasoner}.

\begin{table}[!t]
    \centering
    \caption{Results on MMR. $^{*}$ = trained on MMR training set. Best results are in bold and second best are underlined.}
    \label{tab:mmr}
    \footnotesize
    \setlength{\tabcolsep}{1.5pt}
    \newcommand{\venue}[2]{{\scriptsize\textcolor{gray}{\textit{#1'#2}}}}
    \resizebox{\linewidth}{!}{%
    \begin{tabular}{l l l | cc | cc | cc | cc}
        \toprule
        \multirow{3}{*}{\textbf{Method}} & \multirow{3}{*}{\textbf{Venue}} & \multirow{3}{*}{\textbf{Base Model}}
        & \multicolumn{2}{c|}{\textbf{val}} & \multicolumn{6}{c}{\textbf{test}} \\
        \cmidrule(lr){4-5} \cmidrule(lr){6-11}
        & & & \multicolumn{2}{c|}{Obj \& Part} & \multicolumn{2}{c|}{Obj \& Part} & \multicolumn{2}{c|}{Obj} & \multicolumn{2}{c}{Part} \\
        & & & gIoU & cIoU & gIoU & cIoU & gIoU & cIoU & gIoU & cIoU \\
        \midrule
        LISA~\cite{lisa}            & \venue{CVPR}{24} & LLaVA-7B      & 13.8 & 18.3 & 14.5 & 17.9 & 23.5 & 25.1 &  6.6 &  7.9 \\
        GSVA~\cite{gsva}            & \venue{CVPR}{24} & LLaVA-7B      & 14.6 & 25.1 & 15.5 & 24.8 & 26.4 & 34.3 &  6.0 & 11.6 \\
        GLaMM~\cite{glamm}          & \venue{CVPR}{24} & Vicuna-7B     & 12.6 & 19.2 & 13.3 & 18.7 & 23.7 & 31.9 &  3.9 &  6.4 \\
        M2SA$^{*}$~\cite{mmr}       & \venue{ICLR}{25} & LLaVA-7B      & 27.8 & \textbf{48.6} & 30.9 & \textbf{46.8} & 41.0 & \textbf{55.6} & 13.5 & \textbf{27.0} \\
        V.R.$^{\ddagger}$~\cite{visionreasoner} & \venue{ICLR}{26} & Qwen2.5-VL-7B & 26.7 & 21.4 & 28.4 & 21.7 & 37.2 & 26.5 & 11.5 &  8.7 \\
        StAR~\cite{star}            & \venue{ECCV}{26} & Qwen2.5-VL-7B & 29.8 & 26.3 & 32.4 & 27.2 & 44.4 & 33.3 & 14.3 & 11.7 \\
        StAR~\cite{star}            & \venue{ECCV}{26} & Qwen3-VL-8B   & \underline{31.5} & 27.0 & \underline{33.9} & 26.8 & \underline{45.0} & 33.6 & \underline{15.3} & 11.8 \\
        \midrule
        \rowcolor{gray!15}
        \textbf{Ours} & & \textbf{Qwen3-VL-8B} & \textbf{33.3} & \underline{29.4} & \textbf{35.7} & \underline{30.1} & \textbf{50.4} & \underline{37.6} & \textbf{17.4} & \underline{12.8} \\
        \bottomrule
    \end{tabular}%
    }
    
    \par\vspace{2pt}
    \begin{minipage}{\linewidth}\scriptsize $^{\ddagger}$V.R.: VisionReasoner~\cite{visionreasoner}.\end{minipage}
\end{table}

\subsection{Comparison with State-of-the-Art Methods}
\label{sec:main_results}

\noindent\textbf{Reasoning Segmentation.}
\label{sec:sota_reasonseg}
ReasonSeg~\cite{lisa} contains implicit queries requiring world knowledge or
reasoning. The official protocol excludes ambiguous pixels from IoU, whereas some
public implementations treat them as foreground, so we group the results in
\cref{tab:reasonseg} accordingly. Under the official protocol, GR-SSD achieves the best gIoU and
cIoU on both splits, reaching 77.1 and 73.6 on test, 9.4 and 5.5 points above the
strongest compared results; it also achieves the best test results when ambiguous
pixels count as foreground.
\Cref{fig:disc_ignore} shows how this treatment affects the evaluation of grounding.
In the first example, the baseline predicts ``rope for hanging laundry'' and
segments the knot, whereas GR-SSD predicts ``clothesline'' and segments the
annotated line; in the second, both predict ``handrail'', but GR-SSD delineates
the handrail while the baseline also covers the surrounding railing.
Counting ambiguous pixels as foreground turns these uncertain regions into
required parts of the target, rewarding coverage of connected structures over
precise grounding of the annotated object or part, and thus reverses the ranking
obtained under the official protocol in both examples.

\noindent\textbf{Multi-Type Reasoning Segmentation.}
ReasonSeg-X, introduced alongside StAR~\cite{star}, evaluates
four reasoning types: commonsense, comparative/relational,
function/purpose, and compositional.
As shown in \cref{tab:reasonsegx}, GR-SSD achieves the best
overall gIoU and cIoU on both validation and test splits
among the compared methods.
It further achieves the highest gIoU in three of the four
reasoning types: commonsense, comparative/relational,
and compositional.
The largest improvement over StAR occurs on compositional
queries, where gIoU increases from 37.0 to 42.3.
This 5.3-point gain is particularly significant in a category
where all compared methods attain their lowest gIoU,
reflecting the difficulty of jointly resolving multiple
conditions.
These results highlight GR-SSD's effectiveness across
diverse reasoning demands, with particular strength in
fine-grained target selection under interacting constraints.

\noindent\textbf{Multi-Granularity Reasoning Segmentation.}
\label{sec:sota_mmr}
MMR~\cite{mmr} evaluates multi-target reasoning segmentation at object and part levels.
Without training on MMR, GR-SSD achieves state-of-the-art
gIoU across all evaluated splits, reaching 33.3 on val and
35.7 on the mixed test set, surpassing the previous best by
1.8 points on both as shown in \cref{tab:mmr}.
On the object-only and part-only test subsets, the gIoU gains
over the previous best are 5.4 and 2.1 points, respectively.
While M2SA-7B, trained on MMR, achieves the highest cIoU on all splits,
GR-SSD achieves the best cIoU among methods trained without MMR, improving
on the previous best by 2.4 points on val and 2.9 points on the mixed test set. These results demonstrate GR-SSD's zero-shot generalization
to MMR and its ability to identify and segment multiple
targets at both object and part levels.

\subsection{Ablation Study}

\label{sec:abl_ssd}
\noindent\textbf{Complementarity of Graph-Guided Reasoning and SSD.}
As shown in \cref{tab:SSD_ablation}, adding either
graph-guided reasoning or SSD to the baseline (first row)
improves gIoU on both benchmarks.
The full model achieves the highest gIoU and cIoU on both.
Its gIoU gains over the baseline exceed the sum of
the individual gains:
3.6 versus 2.9 points on ReasonSeg, and
4.8 versus 3.4 points on ReasonSeg-X.
These results are consistent with complementary roles: 
graph-guided reasoning grounds target selection in scene evidence, 
while SSD helps preserve the inferred target’s identity and granularity during mask prediction.
\begin{table}[h]
    \centering
\caption{Ablation of graph-guided reasoning and SSD (test splits). All reasoners use $R_{\text{seg}}$, graph-guided ones also $R_G$. Without SSD, SAM~3 takes the same labels as text and boxes as exemplars.}
    \label{tab:SSD_ablation}
\small
\setlength{\tabcolsep}{3pt}
\begin{tabular*}{0.9\linewidth}{@{\extracolsep{\fill}}ccc|cccc@{}}
    \toprule
        \multirow{2}{*}{\shortstack{Seg.\\reward}} & \multirow{2}{*}{\shortstack{Graph-guided\\reasoning}} & \multirow{2}{*}{SSD}
        & \multicolumn{2}{c}{ReasonSeg} & \multicolumn{2}{c}{ReasonSeg-X} \\
        \cmidrule(lr){4-5} \cmidrule(lr){6-7}
        & & & gIoU & cIoU & gIoU & cIoU \\
        \midrule
        \checkmark &            &            & 73.5 & 69.3 & 54.7 & 49.1 \\
        \checkmark & \checkmark &            & 74.4 & 67.9 & 56.6 & 49.4 \\
        \checkmark &            & \checkmark & 75.5 & 71.2 & 56.2 & 49.1 \\
        \checkmark & \checkmark & \checkmark & \textbf{77.1} & \textbf{73.6} & \textbf{59.5} & \textbf{50.8} \\
        \bottomrule
    \end{tabular*}
\end{table}

\noindent\textbf{Contributions of Scene-Graph Components.}
\label{sec:ablation_graph}
We perform inference-time ablations by individually
removing node labels, node bounding boxes, attributes,
or edges from the generated scene graphs before
target prediction.
As shown in \cref{fig:graph_components}, all
ablations reduce gIoU on the ReasonSeg-X test set,
both overall and across all four reasoning types.
Removing labels yields the largest overall drop
(2.5 points), most strongly affecting compositional
queries (4.6 points). For comparative/relational queries, removing edges
produces the largest decline (2.8 points).
These findings highlight the differing contributions
of node information and explicit relations across
reasoning types.

\definecolor{gcLabel}{HTML}{2A78D6}
\definecolor{gcBox}{HTML}{EB6834}
\definecolor{gcEdge}{HTML}{1BAF7A}
\definecolor{gcAttr}{HTML}{EDA100}
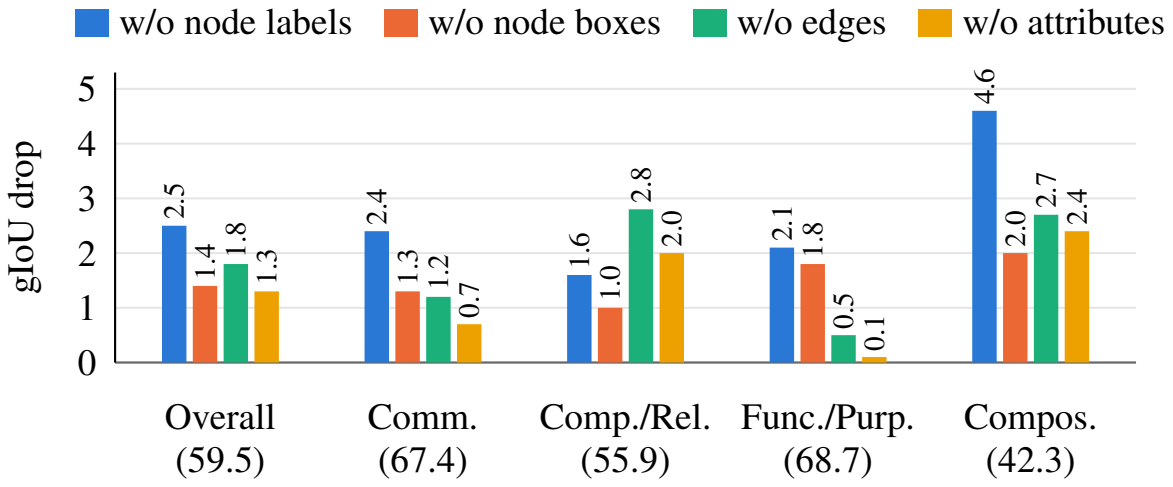
\begin{figure}[h]
    \centering
    \begin{tikzpicture}
    \begin{axis}[
        width=\linewidth, height=3.5cm,
        ybar=1.2pt, bar width=4.6pt, enlarge x limits=0.13,
        ymin=0, ymax=5.3, ytick={0,1,2,3,4,5},
        ylabel={gIoU drop}, label style={font=\scriptsize},
        symbolic x coords={Overall,Comm,Comp,Func,Compos},
        xtick=data, xticklabels={Overall\\(59.5), Comm.\\(67.4), Comp./Rel.\\(55.9), Func./Purp.\\(68.7), Compos.\\(42.3)},
        xticklabel style={align=center, font=\scriptsize}, yticklabel style={font=\scriptsize},
        /pgf/number format/assume math mode=true, axis y line*=left,
        axis x line*=bottom, x axis line style={draw=black!60, thin}, tick style={draw=none},
        ymajorgrids, grid style={gray!20},
        legend style={font=\scriptsize, at={(0.5,1.03)}, anchor=south, legend columns=4, draw=none,
                      /tikz/every even column/.append style={column sep=4pt}},
        legend image code/.code={\draw[#1, draw=none] (0cm,-0.08cm) rectangle (0.22cm,0.1cm);},
        nodes near coords={\pgfmathprintnumber[fixed, fixed zerofill, precision=1]{\pgfplotspointmeta}},
        nodes near coords align={horizontal},
        every node near coord/.append style={font=\fontsize{5.5}{5.5}\selectfont, inner sep=1pt, rotate=90, text=black},
    ]
    \addplot[fill=gcLabel, draw=none] coordinates {(Overall,2.5)(Comm,2.4)(Comp,1.6)(Func,2.1)(Compos,4.6)};
    \addplot[fill=gcBox, draw=none] coordinates {(Overall,1.4)(Comm,1.3)(Comp,1.0)(Func,1.8)(Compos,2.0)};
    \addplot[fill=gcEdge, draw=none] coordinates {(Overall,1.8)(Comm,1.2)(Comp,2.8)(Func,0.5)(Compos,2.7)};
    \addplot[fill=gcAttr, draw=none] coordinates {(Overall,1.3)(Comm,0.7)(Comp,2.0)(Func,0.1)(Compos,2.4)};
    \legend{w/o node labels, w/o node boxes, w/o edges, w/o attributes}
    \end{axis}
    \end{tikzpicture}
    \caption{gIoU drop on the ReasonSeg-X test set when one scene-graph component is removed; parentheses: full-graph gIoU.}
    \label{fig:graph_components}
\end{figure}

\subsection{Analysis of Semantic--Spatial Decoupling}
\label{sec:disc_ssd}

\noindent\textbf{Contributions of Decoder Architecture.}
To assess SSD's architectural contribution, we train a
four-layer variant of SAM~3's head, denoted SAM~3$^\dagger$, with SSD's decoder depth, training setup, and distillation but SAM~3's own set-prediction loss.
This control retains SAM~3's box-as-exemplar prompting,
and all decoders receive identical target labels and boxes
from the reasoner.
As shown in \cref{tab:disc_sam3ctrl}, SAM~3$^\dagger$
improves gIoU over frozen SAM~3 by 1.0--2.2 points.
SSD consistently outperforms this control, achieving
further gIoU gains of 1.0 and 0.5 points on ReasonSeg
val and test, and 1.7 and 1.8 points on ReasonSeg-X
val and test, respectively, while using 41\% fewer
trainable parameters.
Under otherwise matched training, these results support the
effectiveness of SSD's decoder architecture, which uses
text to specify the target and box geometry to guide an
adaptive spatial search.

\begin{table}[h]
    \centering
    \caption{Architecture \vs training recipe. SAM~3$^\dagger$ is SAM~3's four-layer decoder trained with our setup and distillation but its set-prediction loss. All decoders take the same reasoner outputs.}
    \label{tab:disc_sam3ctrl}
    \footnotesize
    \setlength{\tabcolsep}{2.5pt}
    \begin{tabular}{l | cc cc | cc cc}
        \toprule
        \multirow{3}{*}{Decoder}
        & \multicolumn{4}{c|}{ReasonSeg} & \multicolumn{4}{c}{ReasonSeg-X} \\
        \cmidrule(lr){2-5} \cmidrule(lr){6-9}
        & \multicolumn{2}{c}{val} & \multicolumn{2}{c|}{test} & \multicolumn{2}{c}{val} & \multicolumn{2}{c}{test} \\
        & gIoU & cIoU & gIoU & cIoU & gIoU & cIoU & gIoU & cIoU \\
        \midrule
        SAM~3                           & 76.2 & 71.2 & 74.4 & 67.9 & 59.8 & 57.1 & 56.6 & 49.4 \\
        SAM~3$^\dagger$                 & 77.8 & 72.8 & 76.6 & 72.1 & 60.8 & 58.9 & 57.7 & 50.5 \\
        \midrule
        \textbf{SSD (ours)}             & \textbf{78.8} & \textbf{74.3} & \textbf{77.1} & \textbf{73.6} & \textbf{62.5} & \textbf{59.5} & \textbf{59.5} & \textbf{50.8} \\
        \bottomrule
    \end{tabular}
\end{table}

\noindent\textbf{Robustness to Box Perturbations.}
MLLM-predicted boxes may omit target regions or include
surrounding distractors. To assess sensitivity to these
localization errors, we apply controlled shifts and
rescaling to tight boxes enclosing each ground-truth
component. Target phrases are generated once per sample and held fixed
across perturbations.
As shown in \cref{tab:disc_box}, SSD consistently
outperforms both baselines in gIoU under all tested box
perturbations on the ReasonSeg and ReasonSeg-X test sets.
A 15\% box shift reduces SSD's gIoU by only 1.1--1.6
points, compared with 9.6--15.2 points for SAM~2 and
27.8--36.9 points for SAM~3.
When boxes are rescaled by factors of $0.5$ or $2$,
SSD maintains gIoU above 63, whereas both baselines
fall below 50.
Across all tested perturbations, SSD achieves
approximately 1.4--2.9$\times$ the gIoU of SAM~3,
highlighting its greater tolerance to localization errors.

\begin{table}[h]
    \centering
    \caption{Box-perturbation robustness (gIoU, test splits): tight ground-truth (GT) boxes shifted or rescaled, text fixed. SAM~2 gets only boxes; SAM~3 and SSD also text. Best in bold.}
    \label{tab:disc_box}
    \footnotesize
    \setlength{\tabcolsep}{2pt}
    \resizebox{\columnwidth}{!}{%
    \begin{tabular}{l | c | ccc | cccc}
        \toprule
        \multirow{2}{*}{Decoder}
        & \multirow{2}{*}{GT box}
        & \multicolumn{3}{c|}{Shift ($\times$ box size)}
        & \multicolumn{4}{c}{Scale} \\
        \cmidrule(lr){3-5} \cmidrule(lr){6-9}
        & & 0.15 & 0.30 & 0.50
        & $\times$0.5 & $\times$0.75
        & $\times$1.5 & $\times$2 \\
        \midrule
        \multicolumn{9}{l}{\textit{ReasonSeg test}} \\
        SAM~2
        & 87.0 & 71.8 & 45.8 & 18.5
        & 29.5 & 60.4 & 56.8 & 34.1 \\
        SAM~3
        & \textbf{87.9} & 51.0 & 29.6 & 21.3
        & 25.2 & 40.3 & 60.3 & 48.1 \\
        SSD (ours)
        & 85.7 & \textbf{84.1} & \textbf{78.2} & \textbf{59.0}
        & \textbf{67.1} & \textbf{82.4}
        & \textbf{83.8} & \textbf{81.3} \\
        \midrule
        \multicolumn{9}{l}{\textit{ReasonSeg-X test}} \\
        SAM~2
        & \textbf{91.8} & 82.2 & 56.9 & 24.8
        & 38.4 & 73.2 & 69.2 & 44.8 \\
        SAM~3
        & 88.2 & 60.4 & 33.9 & 18.7
        & 25.0 & 45.4 & 58.6 & 43.7 \\
        SSD (ours)
        & 84.3 & \textbf{83.2} & \textbf{76.6} & \textbf{54.5}
        & \textbf{63.4} & \textbf{82.0}
        & \textbf{80.3} & \textbf{73.5} \\
        \bottomrule
    \end{tabular}%
    }
\end{table}

\subsection{Qualitative Analysis}
\label{sec:abl_qualitative}
\begin{figure}[h]
    \centering
    \includegraphics[width=\columnwidth]{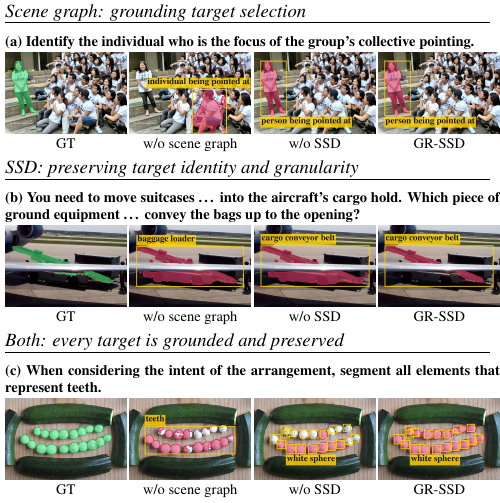}
    \caption{Qualitative comparison with the ablations of \cref{tab:SSD_ablation}. Each example shows ground truth (green), the reasoner trained without the scene graph + SSD, our reasoner + SAM~3 (w/o SSD), and GR-SSD. Masks in red; boxes in yellow with labels.}
    \label{fig:qualitative}
\end{figure}

\Cref{fig:qualitative} revisits the target-selection and preservation
failures from the introduction. The ablations pair SSD with a reasoner
trained without scene graphs, or replace SSD with SAM~3 while keeping
the reasoner's labels and boxes fixed.
In (a), the reasoner without graph guidance selects the wrong person,
whereas the graph-guided reasoner uses the pointing relation to find
the correct one.
In (b), both decoders receive ``cargo conveyor belt'' and the same box
covering the broader loading equipment; SAM~3 also segments the
chassis, while SSD isolates the belt.
In the multi-target case (c), the graph-guided reasoner names the
individual white spheres representing teeth, and SSD covers them more
completely than either ablation.
Overall, scene-graph reasoning selects the intended targets, and SSD
preserves their extent and granularity in the final masks.
More examples are given in \cref{sec:supp_qualitative}.

\section{Conclusion}
\label{sec:conclusion}
We presented GR-SSD, which grounds fine-grained target selection in scene evidence and preserves target identity and granularity during mask prediction. Its reasoner jointly optimizes query-conditioned scene graph generation and target prediction, directly supervising the evidence for target selection. SSD uses target descriptions to specify what to segment and box geometry solely as soft, adaptive spatial guidance. GR-SSD achieves state-of-the-art gIoU on ReasonSeg, ReasonSeg-X, and MMR, including zero-shot multi-target segmentation on MMR. These results highlight the complementary benefits of direct evidence supervision and decoupling target semantics from spatial guidance across diverse reasoning demands and target granularities.

{
    \small
    \bibliographystyle{ieeenat_fullname}
    \bibliography{main}
}

\setcounter{figure}{0}\renewcommand{\thefigure}{S\arabic{figure}}
\setcounter{table}{0}\renewcommand{\thetable}{S\arabic{table}}
\setcounter{equation}{0}\renewcommand{\theequation}{S\arabic{equation}}
\clearpage
\maketitlesupplementary
\newcommand{\supptocsec}[2]{\noindent\hyperref[#2]{\textbf{\ref*{#2}\enspace #1}}\hfill\textbf{\pageref*{#2}}\par\vspace{2pt}}
\newcommand{\supptocsub}[2]{\noindent\hspace{1em}\hyperref[#2]{\ref*{#2}\enspace #1}\ \dotfill\ \pageref*{#2}\par}
\newcommand{\supptocgap}{\vspace{6pt}}
\par\vspace{2pt}\hrule\vspace{6pt}
\supptocsec{Details of Semantic--Spatial Decoupling}{sec:supp_ssd}
\supptocsub{Architecture}{sec:supp_ssd_arch}
\supptocsub{Training Data}{sec:supp_ssd_data}
\supptocsub{Losses and Distillation}{sec:supp_ssd_loss}
\supptocsub{Inference}{sec:supp_ssd_infer}
\supptocsub{Optimization and Training Seeds}{sec:supp_ssd_opt}
\supptocsub{Comparison with Other Decoders}{sec:supp_compare}
\supptocsub{Architectural and Training Ablations}{sec:supp_ssd_ablation}
\supptocgap
\supptocsec{Details of Scene-Graph-Guided Reasoner}{sec:supp_reasoner}
\supptocsub{Training Data Selection}{sec:supp_data}
\supptocsub{Reference Scene Graphs}{sec:supp_graph}
\supptocsub{Reward and Advantage Computation}{sec:reward_details}
\supptocsub{Optimization and Rollouts}{sec:supp_reasoner_opt}
\supptocsub{Prompts}{sec:prompts}
\supptocgap
\supptocsec{Additional Results}{sec:supp_additional}
\supptocsub{Referring Expression Segmentation}{sec:supp_refcoco}
\supptocsub{Inference Time}{sec:supp_time}
\supptocgap
\supptocsec{Additional Qualitative Results}{sec:supp_qualitative}
\supptocgap
\supptocsec{Ethics Statement}{sec:supp_ethics}
\vspace{4pt}\hrule\vspace{8pt}
\appendix

\section{Details of Semantic--Spatial Decoupling}
\label{sec:supp_ssd}
Semantic--Spatial Decoupling (SSD) predicts a mask for each label--box
pair produced by the reasoner. The label
specifies the target, and the box initializes a soft search region that
the decoder refines at each layer. We describe how SSD updates this
region, how it is trained, and how it combines per-box masks at inference
(\crefrange{sec:supp_ssd_arch}{sec:supp_ssd_opt}). We then compare the
final SSD model with other decoders (\cref{sec:supp_compare}) and
assess the contribution of individual components by retraining variants
on a shorter schedule (\cref{sec:supp_ssd_ablation}).

\subsection{Architecture}
\label{sec:supp_ssd_arch}
\paragraph{Search-state initialization and update.}

For a normalized box $\mathbf{b}=(x_1,y_1,x_2,y_2)$, the search state
starts at the box:

\begin{equation}
  \begin{aligned}
    \mathbf{r}_0 &=
    \left(\tfrac{x_1+x_2}{2},\tfrac{y_1+y_2}{2}\right), \\
    \boldsymbol{\sigma}_0 &=
    \max\!\left(\tfrac{1}{2}(x_2-x_1,\;y_2-y_1),\,\sigma_{\mathrm{init}}\right),
  \end{aligned}
\end{equation}
with an element-wise maximum; $\sigma_{\mathrm{init}}$ keeps the region
from collapsing for very small or thin boxes.
After each decoding layer, a linear search-state head maps
$\mathbf{q}_{\ell+1}$ to offsets
$(\Delta\mathbf{r}_{\ell},\Delta\mathbf{s}_{\ell})$, and the state is
updated as

\begin{align}
    \mathbf{r}_{\ell+1}
    &=
    \operatorname{sigmoid}\big(
        \operatorname{logit}(\mathbf{r}_{\ell})
        \notag \\
    &\qquad
        +
        \tanh(\Delta\mathbf{r}_{\ell})
        \odot \boldsymbol{\sigma}_{\ell}
    \big),
    \\
    \log\boldsymbol{\sigma}_{\ell+1}
    &=
    \operatorname{clip}\big(
        \log\boldsymbol{\sigma}_{\ell}
        +
        \eta\tanh(\Delta\mathbf{s}_{\ell}),
        \notag \\
    &\qquad
        \log\sigma_{\min},\,
        \log\sigma_{\max}
    \big).
\end{align}
These choices keep the search stable.
The $\tanh$ bounds the step that a layer can take.
The center moves in logit space by at most $\boldsymbol{\sigma}_{\ell}$,
\ie, in proportion to the current region, so a small region takes
small steps; the sigmoid keeps the center inside the image without
clipping, and since its slope is at most $\tfrac14$, the center moves
by at most a quarter of the scale per layer.
The scale changes multiplicatively, by at most a factor of $e^{\eta}$
per layer, which keeps it positive and treats growing and shrinking
alike, and the clip keeps its half-extent between $1\%$ and $100\%$ of
the image size, \ie, the region spans from $2\%$ of the image to twice
its size.
The search-state head is initialized to zero, so at the start of
training the region stays at the input box and the decoder learns to
move it only where this helps.

Each layer passes its current state to the query before attending, as
$\mathbf{g}_{\ell}=P_{\mathrm{geo}}([\mathbf{r}_{\ell};\boldsymbol{\sigma}_{\ell}])$
(\cref{sec:ssd}), so the state produced by the last update,
$(\mathbf{r}_L,\boldsymbol{\sigma}_L)$, would not reach the prediction
heads.
We therefore add it once more with a separate projection and a layer
normalization,
$\operatorname{LN}\big(\mathbf{q}_L+P'_{\mathrm{geo}}([\mathbf{r}_L;\boldsymbol{\sigma}_L])\big)$;
this is the query that the mask and presence heads read, written
$\mathbf{q}_L$ in \cref{eq:ssd_prediction} for brevity.
How the masks are turned into the final prediction is given in
\cref{sec:supp_ssd_infer}.

\paragraph{Settings and parameters.}
$L=4$ layers, hidden size $256$, $8$ attention heads, FFN width
$1024$, $\sigma_{\mathrm{init}}=0.025$, $\eta=0.25$,
$\sigma_{\min}=0.01$, and $\sigma_{\max}=1$.
SSD has $6.52$M trainable parameters: the $4.75$M query decoder and
a $1.77$M copy of SAM~3's~\cite{sam3} pixel decoder (three stages of
nearest-neighbor upsampling, $3\times3$ convolution, GroupNorm~\cite{groupnorm}, and
ReLU) initialized from SAM~3's weights.
SSD uses SAM~3's image and text encoders ($807.8$M), fusion
encoder ($9.5$M), and the CLS-token path of its geometry encoder
($4.8$M), all frozen; its pixel-decoder copy reads the same
backbone features as SAM~3's own pixel decoder, which SSD does not
use.
The CLS-token path consists of the CLS embedding, its output
projection, and the encoder layers that attend to the image features.
It does not use SAM~3's box and point encoders ($3.4$M), DETR~\cite{detr} decoder
($11.6$M), dot-product query scorer ($1.2$M), or mask, instance,
semantic, and prompt-attention heads ($0.5$M), $16.7$M in total.
The SSD segmenter thus has $828.6$M parameters against $840.5$M for
SAM~3.
The query-to-text cross-attention uses a zero-initialized output
projection, so it starts as an identity on the query.
The attention pooling of the text tokens and the box-relative term
$P_{\mathrm{rel}}$ in \cref{eq:ssd_prediction} are also
zero-initialized, so they start as the mean of the tokens and as no
box term.

\subsection{Training Data}
\label{sec:supp_ssd_data}
\paragraph{Sample composition.}

HMPL-Instruct~\cite{sam3i} provides targets of three cardinalities (a single
instance, a subset of $N$ instances, and all instances of a category)
with descriptions at four levels (a short category name, a
concept-level description, and simple or complex instructions).
From these targets we build the training samples: positive samples
that pair a target's description with its clean box, with a synthetic
noisy box (described below), or with a box predicted by an untrained
Qwen3-VL~\cite{qwen3vl}, and wrong-text negatives that pair a box with the description
of another target in the same image.
Every run reads the same fixed sequence of these samples, $64$ per
step: $28.3\%$ single-instance, $9.5\%$ subset, and $19.0\%$ all-instance
samples with clean boxes, $23.8\%$ samples with synthetic noisy boxes,
$10.0\%$ with Qwen3-VL boxes, and $9.4\%$ wrong-text negatives.

Positive samples with clean or noisy boxes draw their description as
a short category name, a concept-level description, or an
instruction with probabilities $0.4/0.2/0.4$; samples with Qwen3-VL
boxes keep their own description.
On top of this sequence, three further sources replace positive
samples with clean or noisy boxes, each with its own coin flip:
referring expressions from the RefCOCO/+/g~\cite{refcoco,refcocog,refcocog_umd}
training splits replace
$15\%$ of them ($16\%$ of these samples use the COCO category name of
the referred object instead), synthetic text, user-interface, and chart
images that we render, partly on COCO~\cite{coco} images, $10\%$ of the
rest, and
LVIS~\cite{lvis} / COCO panoptic~\cite{kirillov2019panoptic} samples $10\%$ of
what then remains.
They make up $12\%$, $7\%$, and $6\%$ of all training samples, and
HMPL-Instruct boxes $75\%$.
Their boxes are also imperfect: $30\%$ of the RefCOCO/+/g and LVIS /
COCO panoptic boxes are enlarged around the target, and the synthetic
images use tight ($35\%$), enlarged ($30\%$), truncated ($20\%$), and
shifted ($15\%$) boxes.
To match the wording of the reasoner's labels, we rewrite the text of some
LVIS / COCO panoptic and RefCOCO/+/g samples with simple rules, into
relational phrases (\eg, ``crock pot on the counter'') or role nouns
(\eg, ``player''), keeping their masks and boxes.

No annotation from the validation or test splits of any benchmark is
used.

\paragraph{Noisy boxes.}
Each HMPL-Instruct target comes with precomputed variants of its
box; a noisy sample draws one of five types.

A \emph{parent} box encloses the target in a larger box.
For a part target, it is the box of the whole object the part belongs
to, taken from the part--object annotation of PACO~\cite{paco}.
An object target has no parent, so its parent box is the target box
with its width and height enlarged $1.2$--$2.5\times$ and the target
placed off-center.
Part targets account for $74\%$ of the parent boxes and object targets
for $26\%$; over both, a parent box covers a median $2.1\times$ the
area of the target box.
Of the other types, an \emph{oversized} box enlarges the target box
around it (median
$2.7\times$); an \emph{undersized} box shrinks it about its center
(median $28\%$ of its area); a \emph{truncated} box cuts it on one
side (median $60\%$); and a \emph{shifted} box keeps its size but
moves it (median offset $0.36$ box sizes, covering a median $55\%$
of the target box).
Parent and oversized boxes make up $35\%$ and $31\%$ of the noisy
samples, and each of the other three types about $11\%$.
The ground-truth mask is that of the target in every case, so the
mask may extend beyond the box.

\subsection{Losses and Distillation}
\label{sec:supp_ssd_loss}
\paragraph{Losses.}

A sample may have several boxes $\mathbf{b}_k$ (\eg, one per instance
of a subset target).
For each box, SSD predicts a soft mask $\widehat{M}_k$, the per-pixel
probability $\widehat{M}(\mathbf{u})$ of \cref{eq:ssd_prediction}, and
these masks are combined into the soft union
$\widehat{M}=1-\prod_k(1-\widehat{M}_k)$, the probability that a pixel
belongs to at least one of them.
$\mathcal{L}_{\mathrm{mask}}$ is the sum of a Dice loss~\cite{milletari2016vnet} and a focal
loss~\cite{lin2017focal} ($\alpha=0.25$, $\gamma=2$) between $\widehat{M}$, computed from
the mask logits upsampled to the image resolution, and the ground-truth
mask, which covers all targets of the sample.
$\mathcal{L}_{\mathrm{pres}}$ is a binary cross-entropy between each
box's presence score and $1$ for positive samples or $0$ for
wrong-text negatives.
$\mathcal{L}_{\mathrm{cons}}$ is a smooth-$\ell_1$ distance, on the
pixel-embedding grid, between two union masks predicted for the same
target: one with the sample's own noisy box and one with a second box
drawn at random from the precomputed variants of the target's box.
It is applied to the synthetic noisy samples.
The second box is the clean box in $34\%$ of the pairs, one of the
five noisy types in $58\%$, a larger box that contains the target
together with neighboring objects in $4\%$, and a near-miss box that
barely overlaps it in $4\%$; in $20\%$ of the pairs it is the sample's
own box.
For wrong-text negatives only $\mathcal{L}_{\mathrm{pres}}$ is
applied.

\paragraph{Distillation teachers.}
Both teachers are frozen SAM~3 with the sample's own text and boxes,
evaluated on SSD's pixel-embedding grid, and give one soft mask per
box.
The box-prompt teacher is SAM~3's native prompt (text plus the box
as an exemplar) and keeps its highest-scoring query.
The text-prompt teacher runs SAM~3 on the text alone and keeps up to
$24$ instances whose score (query score times presence) is at least
$0.3$, removing duplicates at a mask IoU of $0.7$; for each box it
merges, by a pixel-wise maximum of their logits, the instances that
lie at least half inside the box, and falls back to the box-prompt
mask when none does.
The teacher whose union mask has the higher IoU with the ground
truth is selected per sample (the box-prompt teacher on ties) and
used only if this IoU is at least $0.5$.
$\mathcal{L}_{\mathrm{KD}}$, a knowledge-distillation loss~\cite{kd}, is
the binary cross-entropy plus Dice loss, on the pixel-embedding grid, between each box's predicted mask
and the sigmoid of the selected teacher's mask logits for that box; it
is applied to samples with clean boxes and with synthetic noisy boxes
(the teachers then receive the noisy box), and to the RefCOCO/+/g and
LVIS / COCO panoptic samples.
Samples with Qwen3-VL boxes, synthetic images, and wrong-text
negatives are not distilled.

\paragraph{Full objective.}
\Cref{eq:ssd_loss}, with the samples to which each term applies
made explicit, gives the loss of one sample as
\begin{equation}
  \begin{aligned}
    \mathcal{L}_{\mathrm{SSD}} ={}& \mathbf{1}_{\mathrm{pos}}\big(\mathcal{L}_{\mathrm{mask}}
      + \lambda_{\mathrm{cons}}\mathbf{1}_{\mathrm{noisy}}\mathcal{L}_{\mathrm{cons}} \\
    &+ \lambda_{\mathrm{KD}}\mathbf{1}_{\mathrm{KD}}\mathcal{L}_{\mathrm{KD}}\big)
      + \lambda_{\mathrm{pres}}\mathcal{L}_{\mathrm{pres}},
  \end{aligned}
\end{equation}
where $\mathbf{1}_{\mathrm{pos}}$ is $1$ for positive samples and $0$
for wrong-text negatives, $\mathbf{1}_{\mathrm{noisy}}$ is $1$ for
samples with a second box (the synthetic noisy samples), and
$\mathbf{1}_{\mathrm{KD}}$ is $1$ for
samples that are distilled and whose selected teacher passes the IoU
threshold.
We use $\lambda_{\mathrm{pres}}=\lambda_{\mathrm{cons}}=0.5$ and
$\lambda_{\mathrm{KD}}=1$.
The loss of a training step is the mean over its $64$ samples.

\subsection{Inference}
\label{sec:supp_ssd_infer}

At inference, SSD decodes each label--box pair predicted by the
reasoner independently.
SAM~3's image encoder runs once per image, and its features are shared
by all pairs; each pair encodes its label with SAM~3's text encoder,
runs the fusion encoder with the text alone, and runs the SSD decoder.
The mask logits are upsampled bilinearly to the image resolution and
thresholded at $0$, \ie, a probability of $0.5$.
A pair whose presence score is below $0.5$ yields an empty mask, and
the masks of the remaining pairs are unioned into the final prediction.

\paragraph{Evaluation metrics.}
Following LISA~\cite{lisa}, we compute gIoU by averaging the IoU
between the predicted and ground-truth foreground masks over all evaluation
samples. We compute cIoU by summing the intersection and union pixel counts
separately over the same samples and dividing the total intersection by the
total union.

\subsection{Optimization and Training Seeds}
\label{sec:supp_ssd_opt}
\paragraph{Schedule and optimization.}
SSD is trained with a single recipe, every component of
which is active from the first step.
We use a warmup--stable--decay schedule.
The learning rate warms up linearly to $10^{-4}$ over the first
$1{,}200$ steps and stays above $0.96\times10^{-4}$ until step $4{,}000$.
It then decays to zero over $500$ steps, after a $25$-step warmup,
starting from the weights at step $4{,}000$ with a new optimizer state.

We use AdamW~\cite{loshchilov2019adamw} with weight decay $0.05$, gradient
clipping at $1.0$, and an effective batch size of $64$; the
pixel-decoder copy uses the same learning rate as the query decoder.
Among the end of the stable phase and $250$ or $500$ decay steps, the
checkpoint at $250$ decay steps ($4{,}250$ steps in total) is selected
on the ReasonSeg and ReasonSeg-X~\cite{star} validation splits; the test splits
are not used for any selection.

\paragraph{Training cost.}
We trained the final SSD model (seed~1) on a single NVIDIA RTX~4090
with an effective batch size of $64$. Reaching the selected checkpoint
at step~$4{,}250$ took approximately $21$ GPU-hours.

\paragraph{Training seeds.}
We trained SSD with three random seeds. In all three runs, validation
selected the checkpoint $250$ steps into learning-rate decay. We evaluated the three checkpoints on NVIDIA H200 GPUs, as we did for all our results, with identical labels and boxes from our reasoner (\cref{tab:supp_seeds});
the results in \cref{sec:experiments} use seed~1. The largest
difference between seeds on any single split was $0.15$ points for
gIoU and $1.12$ points for cIoU. The latter occurred on the ReasonSeg
validation split.

\begin{table}[!h]
\centering
\caption{Final SSD over three training seeds (mean $\pm$ std), with our reasoner's labels and boxes.}
\label{tab:supp_seeds}
\small
\setlength{\tabcolsep}{3pt}
\resizebox{\linewidth}{!}{%
\begin{tabular}{l | cc | cc}
\toprule
 & \multicolumn{2}{c|}{ReasonSeg} & \multicolumn{2}{c}{ReasonSeg-X} \\
 & val & test & val & test \\
\midrule
gIoU & $78.70\pm0.07$ & $77.04\pm0.03$ & $62.40\pm0.08$ & $59.38\pm0.08$ \\
cIoU & $73.87\pm0.58$ & $73.36\pm0.26$ & $59.34\pm0.37$ & $50.81\pm0.05$ \\
\bottomrule
\end{tabular}%
}
\end{table}

\subsection{Comparison with Other Decoders}
\label{sec:supp_compare}

\Cref{sec:ssd} argues that SSD preserves the inferred target during mask
prediction because the text specifies the target while the box provides
only soft spatial guidance.
This section examines that claim with five tests: whether filtering
SAM~3's text masks with the box achieves the same without a new decoder,
whether SSD tolerates imprecise boxes, whether the box still selects
the instance when the text cannot, whether SSD preserves the target's
granularity under a box enclosing a larger object, and whether it
rejects labels and boxes that disagree.
Every SSD result here uses the final model ($4{,}250$ training steps).

\paragraph{Text masks filtered by the box.}
\label{sec:supp_textgate}

Since SAM~3 can already segment from text alone, a natural question is
whether a new decoder is needed to keep the box from overriding the
text.
We therefore evaluate a naive training-free baseline that lets SAM~3
segment the target text and uses the box only to select among the
resulting instances.
\emph{Text only} is SAM~3's official text prompting, with no box.
The \emph{filter} then merges, for each box, only those instances lying
at least half inside it, and yields an empty mask if none does.
All decoders receive the same answers from our reasoner.

\begin{table}[!htb]
    \centering
    \caption{Text-prompted SAM~3 masks filtered by the box, with our reasoner's labels and boxes. Best in bold.}
    \label{tab:supp_textgate}
    \small
    \setlength{\tabcolsep}{2.5pt}
    \resizebox{\linewidth}{!}{%
    \begin{tabular}{l | cc cc | cc cc}
        \toprule
        \multirow{3}{*}{Decoder}
        & \multicolumn{4}{c|}{ReasonSeg} & \multicolumn{4}{c}{ReasonSeg-X} \\
        \cmidrule(lr){2-5} \cmidrule(lr){6-9}
        & \multicolumn{2}{c}{val} & \multicolumn{2}{c|}{test} & \multicolumn{2}{c}{val} & \multicolumn{2}{c}{test} \\
        & gIoU & cIoU & gIoU & cIoU & gIoU & cIoU & gIoU & cIoU \\
        \midrule
        SAM~3 (box prompt)         & 76.2 & 71.2 & 74.4 & 67.9 & 59.8 & 57.1 & 56.6 & 49.4 \\
        SAM~3, text only (no box)  & 65.4 & 58.1 & 67.9 & 61.6 & 35.5 & 34.6 & 30.7 & 27.3 \\
        \quad + filter             & 66.1 & 60.6 & 68.9 & 64.7 & 42.3 & 49.9 & 38.7 & 38.8 \\
        \midrule
        \textbf{SSD (ours)}        & \textbf{78.8} & \textbf{74.3} & \textbf{77.1} & \textbf{73.6} & \textbf{62.5} & \textbf{59.5} & \textbf{59.5} & \textbf{50.8} \\
        \bottomrule
    \end{tabular}%
    }
\end{table}

As shown in \cref{tab:supp_textgate}, with our reasoner's answers,
SAM~3's official text prompting reaches $67.9$ and $30.7$ gIoU on the
test splits, compared with $74.4$ and $56.6$ for its box prompt, so the
predicted description alone does not suffice,
particularly on ReasonSeg-X.
The filter raises this to $68.9$ and $38.7$ but remains below SAM~3's
box prompt in every column, since it can keep only the instances that
the text alone finds.
SSD leads the filtered baseline in every column, by at least $8.2$
gIoU.

\paragraph{Box perturbation.}
\label{sec:supp_box}

To separate the effect of SSD's architecture from that of its training
under imprecise boxes, \cref{tab:supp_box} extends \cref{tab:disc_box}
with cIoU and with SAM~3$^\dagger$, which keeps SAM~3's decoder design,
including its $200$ object queries and the set-prediction loss they
require, but has four layers and is trained with the same data,
schedule, and distillation as SSD (\cref{tab:disc_sam3ctrl}).

As with SSD, its decoder is newly initialized and its pixel-decoder copy is initialized from SAM~3. SAM~3$^\dagger$ has $11.04$M trainable parameters, against $6.52$M for SSD.
The comparison thus contrasts the two decoder designs under identical
training.
Its gIoU columns for SAM~2, SAM~3, and SSD are those of \cref{tab:disc_box}.
For each test sample, we build one tight box per connected component of
the ground-truth mask, ignoring fragments smaller than $64$ pixels and
keeping at most the $10$ largest components.

All boxes of a sample are paired with one fixed text label, generated by
a model without our training, which stays the same under every
perturbation.
A shift moves the box center by the given fraction $s$ of the box width
$w$ and height $h$, $(\Delta x,\Delta y)=s\,(w\cos\theta,\,h\sin\theta)$,
where the direction $\theta$ is derived from a hash of the sample
identifier and the box index, so each box keeps its direction at every
shift magnitude.
A scale multiplies the width and height by the factor around the box
center.
Perturbed boxes are clipped to the image.
Each decoder segments every box of a sample, and the union of these
masks is scored with the official metric, which excludes ambiguous
pixels.
SAM~2 is SAM~2.1-L~\cite{sam2} prompted with the box alone and keeps the
highest-scoring of its multiple masks.
Frozen SAM~3 receives the label and the box as an exemplar and keeps
its top query.
SAM~3$^\dagger$ and SSD output an empty mask for a box whose presence
score is below $0.5$.
We evaluate the $757$ ReasonSeg test samples and $719$ ReasonSeg-X test
samples that have at least one such component and a predicted label.

\begin{table*}[t]
    \centering
    \caption{Box-perturbation robustness (gIoU / cIoU, test splits), extending \cref{tab:disc_box}: tight ground-truth (GT) boxes shifted or rescaled, text fixed. SAM~2 gets only boxes; the other decoders also text. SAM~3$^\dagger$: SAM~3's decoder design in four layers, initialized and trained like SSD (\cref{tab:disc_sam3ctrl}). Best in bold.}
    \label{tab:supp_box}
    \small
    \setlength{\tabcolsep}{3pt}
    \begin{tabular}{l | cc | cc cc cc | cc cc cc cc}
        \toprule
        \multirow{3}{*}{Decoder}
        & \multicolumn{2}{c|}{\multirow{2}{*}{GT box}} & \multicolumn{6}{c|}{Shift ($\times$ box size)} & \multicolumn{8}{c}{Scale} \\
        \cmidrule(lr){4-9} \cmidrule(lr){10-17}
        & \multicolumn{2}{c|}{} & \multicolumn{2}{c}{0.15} & \multicolumn{2}{c}{0.30} & \multicolumn{2}{c|}{0.50}
        & \multicolumn{2}{c}{$\times$0.5} & \multicolumn{2}{c}{$\times$0.75} & \multicolumn{2}{c}{$\times$1.5} & \multicolumn{2}{c}{$\times$2} \\
        & gIoU & cIoU & gIoU & cIoU & gIoU & cIoU & gIoU & cIoU & gIoU & cIoU & gIoU & cIoU & gIoU & cIoU & gIoU & cIoU \\
        \midrule
        \multicolumn{17}{l}{\textit{ReasonSeg test}} \\
        SAM~2           & 87.0 & 82.8 & 71.8 & 52.9 & 45.8 & 28.8 & 18.5 & 12.1 & 29.5 & 18.4 & 60.4 & 41.4 & 56.8 & 33.3 & 34.1 & 20.9 \\
        SAM~3           & \textbf{87.9} & \textbf{88.1} & 51.0 & 38.0 & 29.6 & 20.4 & 21.3 & 15.6 & 25.2 & 17.2 & 40.3 & 26.6 & 60.3 & 57.5 & 48.1 & 45.9 \\
        SAM~3$^\dagger$ & 87.4 & 87.2 & 76.5 & 69.4 & 61.7 & 51.5 & 42.5 & 33.5 & 44.7 & 45.1 & 61.9 & 51.9 & 81.9 & 78.1 & 75.7 & 67.3 \\
        SSD (ours)      & 85.7 & 86.5 & \textbf{84.1} & \textbf{83.4} & \textbf{78.2} & \textbf{72.3} & \textbf{59.0} & \textbf{44.5} & \textbf{67.1} & \textbf{54.7} & \textbf{82.4} & \textbf{79.9} & \textbf{83.8} & \textbf{83.9} & \textbf{81.3} & \textbf{80.6} \\
        \midrule
        \multicolumn{17}{l}{\textit{ReasonSeg-X test}} \\
        SAM~2           & \textbf{91.8} & \textbf{92.4} & 82.2 & 70.5 & 56.9 & 40.8 & 24.8 & 13.4 & 38.4 & 26.3 & 73.2 & 56.9 & 69.2 & 54.3 & 44.8 & 29.9 \\
        SAM~3           & 88.2 & 83.2 & 60.4 & 40.4 & 33.9 & 22.5 & 18.7 & 14.7 & 25.0 & 20.0 & 45.4 & 29.6 & 58.6 & 55.3 & 43.7 & 41.3 \\
        SAM~3$^\dagger$ & 87.8 & 87.1 & 78.2 & 72.3 & 59.3 & 49.3 & 37.3 & 27.2 & 36.9 & 30.8 & 60.1 & 52.1 & \textbf{81.3} & 76.9 & \textbf{73.7} & 64.8 \\
        SSD (ours)      & 84.3 & 85.6 & \textbf{83.2} & \textbf{84.2} & \textbf{76.6} & \textbf{73.9} & \textbf{54.5} & \textbf{45.4} & \textbf{63.4} & \textbf{59.8} & \textbf{82.0} & \textbf{82.7} & 80.3 & \textbf{78.6} & 73.5 & \textbf{69.2} \\
        \bottomrule
    \end{tabular}
\end{table*}

SSD achieves the best cIoU under every shift and rescaling on both test
splits, while SAM~2 and SAM~3 are best only with the exact box.
Large shifts lower cIoU more than gIoU for every decoder (\eg, $59.0$
gIoU and $44.5$ cIoU for SSD at a $50\%$ shift on ReasonSeg test),
indicating that they affect large targets more.

Training with our setup makes SAM~3's decoder far more tolerant of
imprecise boxes: a $15\%$ shift lowers its gIoU on ReasonSeg test from
$87.4$ to $76.5$, whereas frozen SAM~3 drops from $87.9$ to $51.0$.
However, training alone does not close the gap when the box misses part
of the target: under every shift and shrink, SSD leads SAM~3$^\dagger$
by $7.6$--$22.4$ gIoU on ReasonSeg test and by $5.0$--$26.5$ gIoU on
ReasonSeg-X test.
Enlarged boxes, which still contain the whole target, narrow the gap.
At $\times$1.5 and $\times$2, SSD leads by $1.9$ and $5.6$ gIoU on
ReasonSeg test, whereas on ReasonSeg-X test SAM~3$^\dagger$ is ahead by
$1.0$ and $0.2$ gIoU, although SSD retains the higher cIoU ($78.6$
\vs $76.9$ and $69.2$ \vs $64.8$).
With the exact box, SAM~3$^\dagger$ is $1.7$ and $3.5$ gIoU above SSD.
These results are consistent with SSD's design: when an exemplar box
cuts off part of the target, SAM~3$^\dagger$ stays close to what the box
encloses, whereas SSD's geometric bias is finite (\cref{eq:ssd_bias}), allowing its query to extend beyond the box.

\paragraph{Boxes on different instances of the same class.}
\label{sec:supp_sameclass}

Treating the box as soft guidance is useful only if SSD does not achieve
its robustness by ignoring the box.
We test this where the text alone cannot single out the target: images
with several instances of the same category, prompted with the category
name (\eg, ``dog'') and a box on one of them.
From COCO val2017, whose images SSD does not see in training, we take
one pair of same-category instances per image: among the categories
with at least two non-crowd instances covering at least $1\%$ of the
image, one is chosen per image by a hash of the image identifier, and
its two largest instances form the pair if their boxes overlap with an
IoU below $0.5$ ($2{,}188$ pairs).
Each instance is prompted with its tight box and with the box shifted
by $10\%$ and $20\%$ of its size, with the shift directions of
\cref{sec:supp_box}.
A prediction is correct if its IoU with the prompted instance is at
least $0.5$ and higher than its IoU with the other instance.
Switching accuracy counts the pairs in which both instances are
segmented correctly from their tight boxes, and leakage is the fraction
of the other instance's pixels that the prediction covers.

\begin{table}[!htb]
    \centering
    \caption{Same-category instances (COCO val2017, $2{,}188$ pairs; all metrics in \%), text fixed to the category name. Switching: both instances of a pair correct from their tight boxes. Correct: per instance. Leakage: share of the other instance covered (lower is better). Best in bold.}
    \label{tab:supp_sameclass}
    \small
    \setlength{\tabcolsep}{3pt}
    \resizebox{\linewidth}{!}{%
    \begin{tabular}{l | c | ccc | c}
        \toprule
        \multirow{2}{*}{Decoder} & \multirow{2}{*}{Switching} & \multicolumn{3}{c|}{Correct} & \multirow{2}{*}{Leakage} \\
        & & GT box & 10\% shift & 20\% shift & \\
        \midrule
        SAM~2 (box only)           & 94.3 & 96.8 & 91.2 & 72.7 & \textbf{0.7} \\
        SAM~3                      & 71.6 & 84.8 & 36.1 & 13.5 & 10.2 \\
        SAM~3$^\dagger$            & 93.5 & 96.3 & 92.6 & 79.8 & 1.2 \\
        \midrule
        SSD (ours)                 & \textbf{94.4} & \textbf{96.9} & \textbf{96.5} & \textbf{94.2} & 2.1 \\
        \bottomrule
    \end{tabular}%
    }
\end{table}

As shown in \cref{tab:supp_sameclass}, SSD uses the box to select the
instance: it switches targets as often as SAM~2, which sees only the box
($94.4\%$ and $94.3\%$ of the pairs), whereas frozen SAM~3 with the box as an
exemplar switches in only $71.6\%$ of the pairs.
SSD also preserves its target when the box moves: with a $20\%$ shift it
remains correct for $94.2\%$ of the instances, compared with $72.7\%$
for SAM~2, $79.8\%$ for SAM~3$^\dagger$, and $13.5\%$ for frozen SAM~3.

Overall, SSD follows the box when it moves to a different instance and
stays on the target when the box is slightly misplaced, with only
slightly higher leakage than SAM~2 and SAM~3$^\dagger$ ($2.1\%$ \vs $0.7\%$ and $1.2\%$).

\paragraph{Part targets with whole-object boxes.}
\label{sec:supp_granularity}

\Cref{sec:intro} identifies a box enclosing a larger object as a key
failure of box-exemplar prompting: the visual cues of the enclosed
region can lead the segmenter to return that object instead of the
described target.
We test this directly with part targets from the HMPL-Instruct
validation images that appear in no training source of SSD ($387$
parts, one per image).
Each part is prompted with its phrase (\eg, ``bench back'') and either
its tight box or the box of the whole object it belongs to, whose area
is a median $2.9$ times that of the part box.
We report the IoU with the part and the share of the predicted pixels
outside it.

\begin{table}[!htb]
    \centering
    \caption{Part targets prompted with the part phrase and the tight part box or the whole-object box. Outside: share of the prediction outside the part ($0$ for an empty prediction; lower is better). Last column: the $237$ parts whose whole-object box is at least twice the part box. Best in bold.}
    \label{tab:supp_granularity}
    \small
    \setlength{\tabcolsep}{3pt}
    \resizebox{\linewidth}{!}{%
    \begin{tabular}{l | c | ccc | c}
        \toprule
        \multirow{2}{*}{Decoder} & Tight box & \multicolumn{3}{c|}{Whole-object box} & $\geq2\times$ box \\
        & IoU & IoU & IoU $\geq0.5$ (\%) & Outside (\%) & IoU \\
        \midrule
        SAM~2 (box only)           & 59.3 & 31.6 & 25.6 & 67.0 & 16.4 \\
        SAM~3                      & \textbf{70.9} & 34.7 & 31.3 & 63.1 & 17.7 \\
        SAM~3$^\dagger$            & 69.1 & 40.9 & 39.0 & 52.5 & 26.2 \\
        \midrule
        SSD (ours)                 & 66.6 & \textbf{54.8} & \textbf{59.7} & \textbf{37.7} & \textbf{47.1} \\
        \bottomrule
    \end{tabular}%
    }
\end{table}

As shown in \cref{tab:supp_granularity}, SAM~3 is $4.3$ points above SSD
with the tight box.
With the whole-object box, its IoU falls by $36.2$ points and $63.1\%$
of its prediction lies outside the part, whereas SSD loses $11.8$
points and leads every other decoder by at least $13.9$ points.
These results support that SSD better preserves the granularity of the
described target under an enclosing box.
The problem is reduced rather than solved: when the whole-object box is
at least twice the part box, SSD reaches $47.1$, compared with $17.7$
for SAM~3 and $26.2$ for SAM~3$^\dagger$.

\paragraph{Rejecting incompatible label--box pairs.}
\label{sec:supp_presence}

SSD is trained on wrong-text negatives to reject incompatible label--box
pairs through its presence score.
To assess this ability, we construct wrong and matching pairs from
HMPL-Instruct validation images unseen in training.
Each image contributes one pair of targets $(A,B)$ of different concepts
with disjoint regions, where less than $10\%$ of either mask lies inside
the other target's box ($208$ pairs).
A's box is paired with B's phrase (wrong pair) and with A's own phrase
(matching pair), and a pair is rejected if its presence score is below
$0.5$.

\begin{table}[!htb]
    \centering
    \caption{Presence decisions on $208$ label--box pairs (\%). A pair is rejected if its presence score is below $0.5$. Boxed object segmented: wrong pair kept with mask IoU $\geq0.5$ with the boxed target (lower is better). Best in bold.}
    \label{tab:supp_presence_cmp}
    \small
    \setlength{\tabcolsep}{3pt}
    \resizebox{\linewidth}{!}{%
    \begin{tabular}{l | ccc | c | c}
        \toprule
        \multirow{2}{*}{Decoder} & \multicolumn{3}{c|}{Wrong pair rejected} & Boxed object & Matching \\
        & All & Same category & Other & segmented & pair kept \\
        \midrule
        SAM~3           & 0.0 & 0.0 & 0.0 & 78.8 & \textbf{100.0} \\
        SAM~3$^\dagger$ & 52.9 & 41.7 & 63.8 & 36.5 & 95.2 \\
        \midrule
        SSD (ours)      & \textbf{64.9} & \textbf{50.5} & \textbf{79.0} & \textbf{13.5} & 98.6 \\
        \bottomrule
    \end{tabular}%
    }
\end{table}

As shown in \cref{tab:supp_presence_cmp}, frozen SAM~3 rejects none of
the wrong pairs and segments the boxed object in $78.8\%$ of them,
consistent with its box exemplar overriding the target description.
SSD rejects $64.9\%$ of the wrong pairs while retaining $98.6\%$ of the
matching pairs, compared with $52.9\%$ and $95.2\%$ for SAM~3$^\dagger$,
and reduces the segmentation of the boxed object from $36.5\%$ to
$13.5\%$.
Rejection is more difficult when the label names another part of the
same object category (\eg, a box on a knife handle with the phrase
``knife blade''), with $50.5\%$ of such pairs rejected versus $79.0\%$
for other concepts.
These results support that SSD uses the label to specify the target
rather than following the box alone, although closely related concepts
remain challenging.

\subsection{Architectural and Training Ablations}
\label{sec:supp_ssd_ablation}
We compare each ablated SSD variant with a reference that retains all
architectural and training components. We train each configuration
separately, keeping the random seed and underlying sample order fixed
across runs. Each variant follows the data and loss settings in
\cref{sec:supp_ssd_data,sec:supp_ssd_loss} except where the ablation
changes them. To limit training cost, we hold the learning rate constant
for $1{,}500$ steps, then switch to the decay schedule in
\cref{sec:supp_ssd_opt}. We evaluate every run $250$ steps into decay,
at step $1{,}750$. With all components enabled, shortening training from
$4{,}250$ to $1{,}750$ steps reduces gIoU by at most $0.5$ points on
the validation and test sets of ReasonSeg and ReasonSeg-X. 
We first report results on these benchmarks,
then test how well selected variants segment targets under box
perturbations and whether they reject incompatible label--box pairs.

\paragraph{Reasoning benchmarks.}
SSD receives the labels and boxes predicted by our reasoner, the same
predictions as in \cref{tab:reasonseg,tab:reasonsegx}, and we report the
official metric.
\Cref{tab:supp_ssd_ablation} gives the reference gIoU in its first row
and the change from it in every other row, sorted by the mean change.
Each variant is trained once, so changes of a few tenths of a point are
observations for this setting; the controlled tests below
(\cref{tab:supp_box_ablation,tab:supp_presence})
probe the mechanisms behind them.
We report gIoU because cIoU varies more across seeds (\cref{sec:supp_ssd_opt}).

\begin{table}[!htb]
    \centering
    \caption{SSD component ablation (gIoU, shorter schedule). First row: reference; other rows: change when one component is removed, sorted by the mean change. Direct text access: text-initialized query and per-layer text cross-attention.}
    \label{tab:supp_ssd_ablation}
    \small
    \setlength{\tabcolsep}{3.5pt}
    \newcommand{\ns}[1]{\textcolor{gray}{#1}}
    \newcommand{\m}{$-$}
    \resizebox{\linewidth}{!}{%
    \begin{tabular}{l | cc | cc | c}
        \toprule
        \multirow{2}{*}{Removed component}
        & \multicolumn{2}{c|}{ReasonSeg} & \multicolumn{2}{c|}{ReasonSeg-X} & \multirow{2}{*}{Mean} \\
        & val & test & val & test & \\
        \midrule
        Reference (full recipe)  & 78.6 & 77.1 & 62.2 & 59.0 & -- \\
        \midrule
        \multicolumn{6}{l}{\textit{Architecture}} \\
        Geometric attention bias & \m1.5 & \m0.5 & \m0.8 & \m1.1 & \m1.0 \\
        Box-relative logit term  & \m0.4 & 0.0   & \m0.9 & \m0.4 & \m0.4 \\
        Adaptive search          & \m0.2 & \m0.2 & \m0.3 & \m0.4 & \m0.3 \\
        Trained pixel decoder    & \m0.3 & 0.0   & \m0.2 & \m0.3 & \m0.2 \\
        Direct text access       & \m0.1 & 0.0   & \m0.4 & \m0.1 & \m0.1 \\
        \midrule
        \multicolumn{6}{l}{\textit{Training}} \\
        Additional data          & \m1.1 & 0.0   & \m1.6 & \m1.7 & \m1.1 \\
        Distillation             & \m0.7 & \m0.1 & \m0.8 & \m0.6 & \m0.5 \\
        Noisy and MLLM boxes     & 0.0   & 0.0   & +0.2  & \m0.4 & \m0.1 \\
        Wrong-text negatives     & \m0.1 & \m0.3 & +0.1  & +0.1  & 0.0 \\
        Consistency loss         & 0.0   & 0.0   & 0.0   & 0.0   & 0.0 \\
        \bottomrule
    \end{tabular}%
    }
\end{table}

\paragraph{Architecture.}
Among the components that implement geometry-only spatial guidance, the
geometric attention bias (\cref{eq:ssd_bias}) contributes most:
without it, gIoU drops on all four splits, by $0.5$--$1.5$ points.
Keeping the search region fixed at the input box instead of adapting
it, or removing the box-relative logit term, lowers gIoU by up to $0.4$
and $0.9$ points, and replacing the trained copy of the pixel decoder
by SAM~3's frozen one costs up to $0.3$ points.

On the semantic side, the query reads the text tokens directly in two
ways: it is initialized from the pooled text, and it attends to the
text in every layer (\cref{sec:supp_ssd_arch}).
Removing this direct text access lowers gIoU by $0.4$ points on
ReasonSeg-X val and by at most $0.1$ on the other splits.
The query still attends to the fused features $\mathbf{F}$, which
SAM~3's fusion encoder has already conditioned on the text, so the
target semantics can reach the decoder through these features.

\paragraph{Training.}
Distillation and the additional referring-expression, synthetic, and
LVIS / COCO panoptic data contribute most: without them, gIoU drops by
up to $0.8$ and $1.7$ points, on every split except ReasonSeg test.
Training only on clean boxes, which also removes the consistency pairs
since they need box variants, costs $0.4$ points on ReasonSeg-X test
and changes the other splits by at most $0.2$ points.
With the less accurate boxes of the untrained Qwen3-VL-8B, it costs
$0.4$ and $0.5$ points on the ReasonSeg and ReasonSeg-X test splits
($73.9$ \vs $73.5$ and $51.7$ \vs $51.2$ gIoU),
suggesting that exposure to imperfect localization matters more when
the predicted boxes are worse.

Without wrong-text negatives, gIoU drops by $0.3$ points on ReasonSeg
test only.
The consistency loss has no measurable effect on the reasoning
benchmarks, as SSD already predicts nearly the same mask for different
boxes of the same target. Its effect appears only under large box errors, where removing it costs
at most $0.6$ gIoU (\cref{tab:supp_box_ablation}).

\paragraph{Box perturbation.}
To locate the source of SSD's tolerance of imprecise boxes,
\cref{tab:supp_box_ablation} repeats the protocol of
\cref{sec:supp_box} for the variants that change how the box is used or
trained on.
Trained without noisy and MLLM-predicted boxes, SSD gains $1.4$ and
$1.0$ gIoU with the exact box but loses more under large
perturbations than the reference trained with the same schedule:
$14.5$ and $7.5$ points more at a $50\%$ shift and $27.9$ and $17.9$
points more at $\times$0.5.
Training on imperfect boxes therefore contributes, mainly to tolerating
boxes that cut off the target.
The architecture accounts for much of the remaining robustness: without
noisy boxes, SSD keeps $71.7$ and $71.0$ gIoU at a $30\%$ shift, against $29.6$ and
$33.9$ for frozen SAM~3 and $61.7$ and $59.3$ for SAM~3$^\dagger$,
which is trained on noisy boxes with the full schedule.
At shifts of $15\%$ and $30\%$ it stays ahead of SAM~3$^\dagger$ on both
datasets; at a $50\%$ shift and at $\times$0.5, SAM~3$^\dagger$ is ahead
on ReasonSeg and behind on ReasonSeg-X.

Among the geometric components, the attention bias is most important
for shrunken boxes: without it, gIoU drops by $16.0$ and $19.7$ points
at $\times$0.5 and by $4.7$ and $7.3$ at $\times$0.75.
Without adaptive search, gIoU is lower in all conditions but one, by up
to $4.1$ and $6.5$ points, supporting the revision of the search region
during decoding.
The box-relative logit term introduces a trade-off: removing it costs
$0.8$ and $4.3$ gIoU with the exact box but helps when the box cuts off
the target, by $7.9$ and $12.5$ points at $\times$0.5 and $5.6$ and
$4.4$ at a $50\%$ shift.
Although the term only adjusts the logits softly and does not confine
the mask to the box (\cref{sec:ssd}), SSD learns to use it
to favor pixels inside the box, trading some tolerance of shrunken boxes
for higher accuracy with accurate ones.
With the term, SSD still leads every other decoder under every shrink
(\cref{tab:supp_box}).

Removing the direct text access lowers gIoU under every perturbation on
ReasonSeg-X, most at $\times$0.5 ($3.7$ and $3.9$ points on the two
datasets).
Direct access to the text thus helps most when the box covers only part
of the target.

\begin{table}[!htb]
    \centering
    \caption{Box perturbation (gIoU, test splits) of SSD variants (shorter schedule). First row of each dataset: reference; other rows: change when one component is removed. Bold: change of at least $1.0$ point. Direct text access: text-initialized query and per-layer text cross-attention.}
    \label{tab:supp_box_ablation}
    \small
    \setlength{\tabcolsep}{2.5pt}
    \newcommand{\ns}[1]{\textcolor{gray}{#1}}
    \newcommand{\m}{$-$}
    \resizebox{\linewidth}{!}{%
    \begin{tabular}{l | c | ccc | cccc}
        \toprule
        \multirow{2}{*}{Removed component}
        & \multirow{2}{*}{GT box}
        & \multicolumn{3}{c|}{Shift ($\times$ box size)}
        & \multicolumn{4}{c}{Scale} \\
        \cmidrule(lr){3-5} \cmidrule(lr){6-9}
        & & 0.15 & 0.30 & 0.50 & $\times$0.5 & $\times$0.75 & $\times$1.5 & $\times$2 \\
        \midrule
        \multicolumn{9}{l}{\textbf{ReasonSeg test}} \\
        Reference (full recipe)  & 85.3 & 84.0 & 77.6 & 55.4 & 63.6 & 82.6 & 83.6 & 80.8 \\
        \midrule
        \multicolumn{9}{l}{\textit{Geometry}} \\
        Geometric attention bias & \textbf{\m1.9} & \textbf{\m2.3} & \textbf{\m3.3} & \textbf{\m1.3} & \textbf{\m16.0} & \textbf{\m4.7} & \textbf{\m1.3} & \ns{\m0.8} \\
        Adaptive search          & \ns{\m0.5} & \ns{\m0.8} & \ns{\m0.1} & \ns{+0.9} & \textbf{\m4.1} & \textbf{\m1.2} & \ns{\m0.6} & \ns{\m0.5} \\
        Box-relative logit term  & \ns{\m0.8} & \ns{\m0.4} & \textbf{+1.3} & \textbf{+5.6} & \textbf{+7.9} & \ns{+0.4} & \ns{\m0.7} & \ns{\m0.3} \\
        \midrule
        \multicolumn{9}{l}{\textit{Text}} \\
        Direct text access       & \ns{\m0.4} & \ns{\m0.7} & \ns{\m0.7} & \ns{\m0.7} & \textbf{\m3.7} & \textbf{\m1.3} & \ns{\m0.4} & \ns{\m0.4} \\
        \midrule
        \multicolumn{9}{l}{\textit{Training}} \\
        Noisy and MLLM boxes     & \textbf{+1.4} & \ns{+0.5} & \textbf{\m6.0} & \textbf{\m14.5} & \textbf{\m27.9} & \textbf{\m2.7} & \textbf{\m1.0} & \textbf{\m6.1} \\
        Consistency loss         & \ns{0.0} & \ns{0.0} & \ns{\m0.1} & \ns{\m0.6} & \ns{\m0.4} & \ns{0.0} & \ns{0.0} & \ns{0.0} \\
        \midrule[\heavyrulewidth]
        \multicolumn{9}{l}{\textbf{ReasonSeg-X test}} \\
        Reference (full recipe)  & 82.7 & 81.4 & 74.2 & 51.5 & 59.7 & 81.1 & 77.4 & 70.2 \\
        \midrule
        \multicolumn{9}{l}{\textit{Geometry}} \\
        Geometric attention bias & \textbf{\m2.1} & \textbf{\m3.2} & \textbf{\m6.1} & \textbf{\m5.5} & \textbf{\m19.7} & \textbf{\m7.3} & \textbf{\m2.9} & \textbf{\m4.4} \\
        Adaptive search          & \textbf{\m1.1} & \textbf{\m1.0} & \textbf{\m1.3} & \ns{\m0.8} & \textbf{\m6.5} & \textbf{\m2.1} & \textbf{\m1.2} & \textbf{\m2.0} \\
        Box-relative logit term  & \textbf{\m4.3} & \textbf{\m3.8} & \textbf{\m1.3} & \textbf{+4.4} & \textbf{+12.5} & \textbf{\m3.5} & \textbf{\m2.5} & \textbf{\m1.4} \\
        \midrule
        \multicolumn{9}{l}{\textit{Text}} \\
        Direct text access       & \textbf{\m1.5} & \textbf{\m1.5} & \textbf{\m2.0} & \textbf{\m1.3} & \textbf{\m3.9} & \textbf{\m2.6} & \ns{\m0.9} & \textbf{\m1.5} \\
        \midrule
        \multicolumn{9}{l}{\textit{Training}} \\
        Noisy and MLLM boxes     & \textbf{+1.0} & \ns{+0.4} & \textbf{\m3.2} & \textbf{\m7.5} & \textbf{\m17.9} & \textbf{\m1.7} & \textbf{\m2.8} & \textbf{\m7.7} \\
        Consistency loss         & \ns{0.0} & \ns{0.0} & \ns{\m0.2} & \ns{\m0.4} & \ns{\m0.3} & \ns{\m0.1} & \ns{+0.1} & \ns{0.0} \\
        \bottomrule
    \end{tabular}%
    }
\end{table}

\begin{table}[!htb]
    \centering
    \caption{Presence decisions on $208$ label--box pairs (\%, shorter schedule). Boxed object segmented: wrong pair kept with mask IoU $\geq0.5$ with the boxed target.}
    \label{tab:supp_presence}
    \small
    \setlength{\tabcolsep}{4pt}
    \resizebox{\linewidth}{!}{%
    \begin{tabular}{l | c c | c}
        \toprule
        \multirow{2}{*}{SSD} & \multicolumn{2}{c|}{Wrong pair} & Matching pair \\
        & Rejected & Boxed object segmented & Kept \\
        \midrule
        Reference & 61.5 & 17.3 & 99.0 \\
        \quad w/o wrong-text negatives & 0.0 & 40.9 & 100.0 \\
        \bottomrule
    \end{tabular}%
    }
\end{table}

\paragraph{Rejecting incompatible label--box pairs.}

\Cref{tab:supp_presence} repeats the test of \cref{sec:supp_presence}.
Trained without wrong-text negatives, SSD rejects none of the wrong
pairs and segments the boxed object for $40.9\%$ of them, compared with
$17.3\%$ for the reference.
Wrong-text negatives are thus what enable SSD to reject incompatible
label--box pairs, even though their effect on the benchmark scores is
small (\cref{tab:supp_ssd_ablation}).

\definecolor{suppNavy}{HTML}{1E3268}
\definecolor{suppPanel}{HTML}{F5F7FC}
\definecolor{suppGreen}{HTML}{2E8B3E}
\definecolor{suppBrown}{HTML}{A0561C}
\tcbset{grssdprompt/.style={enhanced, colback=suppPanel, colbacktitle=suppPanel,
    colframe=suppNavy, coltitle=suppNavy, boxrule=0.5pt, arc=2pt,
    left=4pt, right=4pt, top=3pt, bottom=3pt, toptitle=1pt, bottomtitle=1pt,
    titlerule=0.5pt, fonttitle=\normalfont\small\bfseries, halign title=flush left}}

\section{Details of Scene-Graph-Guided Reasoner}
\label{sec:supp_reasoner}
The reasoner builds a scene graph of query-relevant objects, attributes, and relations, then uses it alongside the image to predict label--box pairs that SSD decodes into masks.
We describe how we select training queries (Sec.~\ref{sec:supp_data}) and construct reference graphs for supervision (Sec.~\ref{sec:supp_graph}).
We then detail the rewards and group advantages for each pass (Sec.~\ref{sec:reward_details}) and the rollout and optimization settings for joint GRPO~\cite{grpo} training (Sec.~\ref{sec:supp_reasoner_opt}).
Section~\ref{sec:prompts} lists the prompts for both passes and the graph judge.

\subsection{Training Data Selection}
\label{sec:supp_data}
Our training set contains 240 queries: 184 from the ReasonSeg-X~\cite{star} training set, 46 from the ReasonSeg~\cite{lisa} training set, and 10 from HMPL-Instruct~\cite{sam3i}. We start from the 240 ReasonSeg-X training queries and replace those that provide little learning signal. For each query, we sample 64 rollouts from StAR's Stage~1 model and count a rollout as correct if its mask IoU exceeds 0.5. A query is uninformative if at most one or at least 63 of its 64 rollouts are correct, since its group then gives almost no advantage in GRPO. We remove the 56 uninformative function/purpose and commonsense queries but keep all comparative and compositional ones, since these rely most on relational reasoning and are the queries our scene graph is designed to help. The removed queries are replaced with 46 from the ReasonSeg training set and 10 from HMPL-Instruct, selected so that the Stage~1 model produces both correct and incorrect answers among 16 rollouts. 

\subsection{Reference Scene Graphs}
\label{sec:supp_graph}
Reference graphs, which serve as the ground truth for the scene graph reward, are annotated by GPT-6.1 Sol with the prompt in Fig.~\ref{fig:ref_graph_prompt}. For each training query, the annotator receives the image, the same image with the ground-truth instances outlined and numbered, the query, and its reasoning type when available. The graph contains only the nodes needed to answer the query: the targets, every candidate that has to be ruled out (for comparison or ranking queries, every object whose value decides the comparison), reference objects, and both ends of every edge; background objects and objects outside the query's scope are excluded. Each node has a plain object label, an approximate box, and short attributes of at most three words describing one visible property, each listing the same-kind nodes it rules out. Edges encode comparisons that decide the answer (in one direction) and relations linking reference objects or chained conditions; generic relations such as \emph{near} are not used. Labels, attributes, and predicates must not reveal which node is the answer. Finally, the boxes of target nodes are replaced by the tight boxes of their ground-truth masks.

\begin{figure*}[p]
\begin{minipage}[t][\dimexpr\textheight-2pt\relax][t]{\textwidth}
\begin{tcolorbox}[grssdprompt, fontupper=\ttfamily\scriptsize,
    title={Reference scene graph: system prompt}]
You are annotating a query-relevant scene graph for a reasoning segmentation dataset. The graph will be used to supervise a vision-language model's understanding of the image, so it must be correct, must contain exactly what is needed to answer the query, and must not reveal which object is the answer.\par
\smallskip
You receive: (1) the image; (2) the same image with the ground-truth answer instances outlined and numbered (\#1, \#2, ...); (3) the query; (4) the reasoning type, if available.\par
\smallskip
Which nodes to include. A node is included only if the answer cannot be determined without it. Test every node: if it were removed, could a reader still find the answer from the remaining graph and the query? If yes, leave it out. The necessary nodes are:\par
1. Every ground-truth instance (\#1, \#2, ...), as exactly one node each, with "gt\_instance" set to its number; check this before answering. All other nodes have "gt\_instance": null.\par
2. Every candidate the answer has to be told apart from: an object inside the query's scope (category, location, level, area, group) that has to be checked and ruled out to reach the answer. When the query compares or ranks objects, include every object whose value decides the comparison (e.g., to find the second most expensive drink, every drink with its price in the scope; to find the tallest person in a group, every person in that group). Candidates need not be the same kind as the answer: if the answer is a button chosen by the price of the drink above it, the drinks are candidates too.\par
3. Every reference object the query names or the deciding relation needs (e.g., the goal a player stands in front of, the shelf an item sits on, the drink a button selects).\par
4. Both ends of every edge you write.\par
Do not include objects outside the query's scope (e.g., items on other shelves or levels, people outside the named area), even as distractors. Do not include background or context objects that are only nearby or describe the scene; they are not needed to determine the answer. List each needed instance as its own node, even if instances look the same. If an answer is a part of an object (e.g., a handle, one panel of a sign), make that part its own node.\par
\smallskip
Nodes: "id", "label" (a plain object name, e.g., "pole", not "elevating structure"), "gt\_instance", "bbox\_2d" (approximate [x1, y1, x2, y2] in 0-1000 coordinates of the original image) and "attributes".\par
Each attribute is \{"text": ..., "distinguishes\_from": [...]\}.\par
- "text": one short phrase of at most 3 words describing ONE visible thing, e.g., "short brown hair", "light blue shirt", "crouching", "hands on track", "jersey number 20", "120 yen". Keep the details of the same thing together (e.g., "short brown hair", not "brown hair"); put different things in separate attributes. Never write full sentences. Describe only what is visible; never describe what an object is used for, whether it matches the query, or reuse the query's wording.\par
- Give only the attributes needed to decide the answer: the ones that tell candidates apart or show whether a query condition holds (e.g., the price of each drink when prices are compared). Leave out other appearance details.\par
- "distinguishes\_from": ids of other same-kind nodes for which this attribute is clearly NOT true, so that it helps tell this node apart from them. Use [] if none.\par
\smallskip
Edges: \{"subject": node id, "predicate": ..., "object": node id\}. Both ends must be node ids. The predicate is a short plain phrase. Write only the relations needed to determine the answer:\par
- If the query compares or chooses among objects, write the comparison edges that decide the answer (e.g., larger than, closer to the camera than, more expensive than). Write each comparison in one direction only.\par
- If the query involves interactions, write them (e.g., holding, pushing, looking at, riding).\par
- If the query involves a reference object or a chain of conditions, write the edges that link them (e.g., on, inside, part of, attached to, selects).\par
- Write a spatial relation (e.g., left of, behind) only when the position decides the answer. When the query refers to an object's own left or right, write the relation from that object's point of view and say so (e.g., "on the character's left side").\par
- Express shared group membership (same team, same row, same set) with an attribute on each member instead of linking every member to one node.\par
- A fact that involves two objects (holding, inside, outside, in front of, looking at) must be an edge between their nodes, not an attribute.\par
- Do not write edges that only restate an attribute difference (e.g., "differs in color from"), and do not add generic relations such as near or next to.\par
Each relation must be a visible fact, never the conclusion the query asks for (e.g., not "will lift last").\par
\smallskip
Rules:\par
- Never mark the answer in labels, attributes, or predicates (no "target", "answer", "correct", "the one ...").\par
- A reader who sees only the graph and the query must be able to pick the answer node(s). If any one node is removed, they should no longer be able to.\par
- State only facts visible in the image. If you are unsure about an attribute or relation, leave it out.\par
- key\_evidence may only use facts that appear as nodes, attributes, or edges in the graph.\par
\smallskip
Output only JSON:\par
\{"nodes": [...], "edges": [...], "key\_evidence": "one sentence explaining which nodes, attributes and edges determine the answer, using node ids"\}\par
\end{tcolorbox}
\caption{System prompt used by GPT-6.1 Sol to annotate the reference scene graphs (Sec.~\ref{sec:supp_graph}).}
\label{fig:ref_graph_prompt}
\end{minipage}
\end{figure*}

\subsection{Reward and Advantage Computation}
\label{sec:reward_details}

\paragraph{Node grounding reward.}
Using the Hungarian matching~\cite{hungarian} $\phi$ between predicted and
reference graph nodes, we compute
\begin{equation}
  \begin{aligned}
    \rho_j &=
    \rho\big(\mathrm{IoU}(b_{\phi(j)}^{G},b_j^{G,*})\big), \\
    R_{\mathrm{node}} &=
    \frac{\sum_j\omega_j\rho_j}{\sum_j\omega_j}.
  \end{aligned}
  \label{eq:graph_node_reward}
\end{equation}
Here $\rho$ rises linearly from $0$ to $1$ over IoU
$0.3$--$0.7$, with $\omega_j=2$ for target nodes and
$1$ otherwise. The same localization scores are used
for the endpoints in the relation reward.

\paragraph{Judge probability.}
The judge, Qwen3.5-2B~\cite{qwen3.5}, is text only and is served by vLLM~\cite{vllm} in bf16 on the training node.
Each premise--hypothesis pair is inserted into the judge prompt
(\cref{sec:prompts}) and rendered with the Qwen3.5 chat template with
thinking disabled, \ie, the assistant turn starts with an empty
\texttt{<think></think>} block.
We request a single greedy token with its top-$20$ log-probabilities and read
\begin{equation}
  J(p,h)=\frac{\Pr(\texttt{yes})}{\Pr(\texttt{yes})+\Pr(\texttt{no})},
  \label{eq:judge_prob}
\end{equation}
where $\Pr(\texttt{yes})$ and $\Pr(\texttt{no})$ sum the probabilities of the top-$20$ tokens that equal \texttt{yes} or \texttt{no} after lowercasing and stripping spaces.
$J=0$ if neither appears. Identical pairs are evaluated once and cached across training steps.

\paragraph{Scene graph reward.}
The positive part of $R_G$ is a weighted mean of four components with
$\tilde{w}_{\mathrm{node}}=0.35$, $\tilde{w}_{\mathrm{attr}}=0.20$,
$\tilde{w}_{\mathrm{disc}}=0.20$, and $\tilde{w}_{\mathrm{edge}}=0.25$.
A component for which the reference graph has nothing to score (\eg, no edges) is dropped, and the remaining weights are renormalized.
An attribute counts as stated if $J(p,h)\geq0.5$. A predicted edge on a matched node pair earns $\mathrm{loc}\cdot\big(0.3+0.7\,J(p,h)\big)$, where $\mathrm{loc}$ is the localization score of its weaker endpoint; each reference edge keeps its best predicted edge.
The penalty $P$ is the sum of the terms in \cref{tab:supp_graph_penalty}. $R_G$ is clipped at $-1$, and a graph that is missing, truncated, or not valid JSON receives $R_G=-1$.

\begin{table}[!htb]
  \centering
  \caption{Penalty terms of $P$ in the scene graph reward. Cap: maximum total of a term.}
  \label{tab:supp_graph_penalty}
  \footnotesize
  \setlength{\tabcolsep}{3pt}
  \begin{tabular}{@{}>{\raggedright\arraybackslash}p{0.755\linewidth}cc@{}}
      \toprule
      Term & Per item & Cap \\
      \midrule
      \textbf{Contradiction:} a distinguishing attribute of another node stated on this
      node ($J\geq0.7$) / a reference edge stated in the reverse direction ($J\geq0.5$)
      & $0.1$ / $0.05$ & $0.3$ \\ \addlinespace[2.5pt]
      \textbf{Duplicate:} two nodes with the same label and box IoU $>0.9$ & $0.05$ & $0.2$ \\ \addlinespace[2.5pt]
      \textbf{Extra node:} a node not matched to any reference node & $0.02$ & $0.1$ \\ \addlinespace[2.5pt]
      \textbf{Extra edge:} an edge between matched nodes that the reference graph does not relate
      & $0.02$ & \multirow{4}{*}{$0.2$} \\ \addlinespace[2.5pt]
      \textbf{Unmatched edge:} an edge with an endpoint not matched to a reference node & $0.01$ & \\ \addlinespace[2.5pt]
      \textbf{Dangling edge:} an endpoint that is not a node of the graph & $0.02$ & $0.1$ \\ \addlinespace[2.5pt]
      \textbf{Overlong:} attributes beyond six per node, edges beyond two per node pair & $0.02$ & -- \\ \addlinespace[2.5pt]
      \textbf{Leakage:} a label, attribute, or predicate containing \emph{answer}, \emph{target},
      or \emph{query} (unless the query does), or repeating the query & $0.3$ & -- \\ \addlinespace[2.5pt]
      \textbf{Length:} a graph longer than $1{,}000$ tokens & $0.3$ & -- \\
      \bottomrule
  \end{tabular}
\end{table}

\paragraph{Component normalization.}
For each query, we first rescale $R_{\mathrm{mask}}$
to $[0,1]$. For each accuracy component
$a\in\{\mathrm{mask},\mathrm{box},\mathrm{label}\}$,
let $\mu_a$ and $\sigma_a$ denote its mean and standard
deviation over all $n_y$ answer rollouts, before REST~\cite{star}:
\begin{equation}
  Z_{i,a}=
  \begin{cases}
    (R_{a,i}-\mu_a)/\sigma_a,
      & \text{if }\sigma_a\geq\delta, \\
    0, & \text{otherwise}.
  \end{cases}
  \label{eq:reward_normalization}
\end{equation}
We use $\delta=0.05$ to suppress near-tied
components. The normalized components are combined
with format and non-repetition rewards to form
$R_{\mathrm{seg}}$, which is then used for REST selection.

\paragraph{Group advantages.}
After REST, rewards are standardized separately within
each query's retained graph and answer groups.
For either group, let $R_i$ denote the corresponding
reward, and let $\mu$ and $\sigma$ be its mean and
standard deviation over the $m$ retained rollouts:
\begin{equation}
  A_i=\frac{R_i-\mu}{\sigma+\varepsilon}.
  \label{eq:advantage}
\end{equation}
Applying this calculation to graph and answer rewards
gives $A_i^G$ and $A_i^{\mathrm{seg}}$, respectively.
A group whose retained rewards all tie receives
zero advantage.

\subsection{Optimization and Rollouts}
\label{sec:supp_reasoner_opt}

The reasoner starts from StAR's Stage~1 model~\cite{star}, \ie,
Qwen3-VL-8B~\cite{qwen3vl} with its LoRA~\cite{lora} adapter, and
continues training this adapter (rank $64$, $\alpha=64$, all linear
layers of the language model); the vision encoder is frozen.
Each step takes $8$ training queries and both of their tasks (scene graph and segmentation): for each query we sample $n_G=64$ graphs and $n_y=64$ answers at temperature $1.0$, and REST keeps the $m=16$ rollouts with the $8$ highest and $8$ lowest rewards of each group.
The full response is limited to $2{,}048$ tokens. We use AdamW~\cite{loshchilov2019adamw} with learning rate $5{\times}10^{-6}$, weight decay
$0.001$, gradient clipping at $1.0$, and a global batch size of $16$,
without KL or entropy regularization.
Training runs for $300$ steps ($10$ epochs over the $240$ queries) and takes $23.8$ hours on four NVIDIA H200 GPUs; the frozen SSD computes the masks for the rewards, and the judge (Qwen3.5-2B~\cite{qwen3.5}) runs as a separate server on the same node.

\raggedbottom 
\subsection {Prompts}
\label{sec:prompts}
The prompts of the reasoner's two passes, used in both training and inference, and the prompt of the graph judge, used for the scene graph reward, are shown below.
\begin{tcolorbox}[grssdprompt, fontupper=\ttfamily\scriptsize\raggedright\frenchspacing,
    title={Pass~1: scene-graph generation}]
\textit{System:} You are a helpful assistant.\par
\smallskip
\textit{User:}\par
<image>\par
Build a scene graph of only what is needed to answer it. Question: "\textit{\{Question\}}". Do not answer it. Nodes: list an object only if the question cannot be answered without it: every possible answer, every candidate that must be compared with or ruled out, and every object the deciding relations refer to. One node per instance, even if several look the same. Leave out background objects. Give each an id, a plain object name as label, a bbox, and only the visible attributes needed to tell candidates apart or check a condition (e.g., a price, a color; no uses, no question wording). Edges: the relationships that determine the answer\mbox{\normalfont\textemdash}such as comparisons between candidates, interactions, links to reference objects, and positions that affect the result. No generic "near" edges; a property of one object is an attribute, not an edge. Double-check no needed instance is missed. Think briefly. Output the thinking in <think> </think> and the graph in <answer> </answer> as compact one-line JSON, e.g., <answer>\{"nodes": [\{"id": "n1", "label": "apple", "bbox\_2d": [10, 100, 200, 210], "attributes": ["red", "cut in half"]\}, \{"id": "n2", "label": "apple", "bbox\_2d": [220, 100, 330, 190], "attributes": ["green", "whole"]\}], "edges": [\{"subject": "n1", "predicate": "larger than", "object": "n2"\}]\}</answer>\par
\end{tcolorbox}

\begin{tcolorbox}[grssdprompt, fontupper=\ttfamily\scriptsize,
    title={Pass~2: segmentation (\textcolor{suppGreen}{whole-image fallback}; \textcolor{suppBrown}{[graph context]} below)}]
\textit{System:} You are a helpful assistant.\par
\smallskip
\textit{User:}\par
<image>\par
Please find "\textit{\{Question\}}" with bbox(es) and point(s). Also provide a short label for each object. \textcolor{suppBrown}{\textit{[graph context]}} First, understand and summarize what the query \mbox{\normalfont\textemdash}"\textit{\{Question\}}"\mbox{\normalfont\textemdash} is likely referring to (which object or concept). Then apply this to the image and find the matched target object(s). Return ALL matching instances and double-check none are missed. \textcolor{suppGreen}{If, after checking the image, nothing in it matches the query, do not guess a box: return exactly one entry with a label describing what the target should look like (e.g., "red warning triangle on the road"), bbox\_2d [0,0,1000,1000] and point\_2d [500,500].} Output the thinking process in <think> </think> and final answer in <answer> </answer> tags. Output the bbox(es) and point(s) inside the interested object(s), along with a short label, in JSON format. i.e., <think> thinking process (step-by-step reasoning) here </think> <answer>[\{"label": "chair", "bbox\_2d": [10,100,200,210], "point\_2d": [30,110]\}, \{"label": "train track", "bbox\_2d": [225,296,706,786], "point\_2d": [302,410]\}]</answer>
\end{tcolorbox}

\begin{tcolorbox}[grssdprompt, fontupper=\ttfamily\scriptsize,
    title={Pass~2: \textcolor{suppBrown}{[graph context]}}]
\textit{With a usable graph} (\textit{\{Graph\}} = the JSON in the Pass~1 \texttt{<answer>}):\par
Here is a scene graph of this image built for this query; it may contain mistakes: \textit{\{Graph\}} Use its objects, attributes and relationships while thinking, but check each one you rely on against the image; when the image and the graph disagree, follow the image.\par
\smallskip
\textit{Otherwise} (graph unparsable or longer than 1,000 tokens):\par
No scene graph is available for this image.\par
\end{tcolorbox}

\begin{tcolorbox}[grssdprompt, fontupper=\ttfamily\scriptsize,
    title={Graph judge (Qwen3.5-2B, thinking disabled)}]
Does the premise state the hypothesis or clearly imply it? Judge meaning only, not whether it is true in the world.\par
Rules:\par
- Synonyms and paraphrases count ("big" = "large").\par
- A more specific premise implies a more general fact ("short brown hair" -> "brown hair"), but not the reverse.\par
- A relation stated from the other side counts if the meaning is the same ("B smaller than A" states "A larger than B"); a reversed direction does not.\par
- Close but different values do not count ("55\% battery" does not state "97\% battery"; "orange" does not state "red").\par
\smallskip
Premise: \textit{\{premise\}}\par
Hypothesis: \textit{\{hypothesis\}}\par
Answer with one word: yes or no.\par
\end{tcolorbox}

\section{Additional Results}
\label{sec:supp_additional}
\subsection{Referring Expression Segmentation}
\label{sec:supp_refcoco}
\Cref{tab:supp_refcoco} reports referring expression segmentation on the testA splits of RefCOCO and RefCOCO+~\cite{refcoco} and the test split of RefCOCOg~\cite{refcocog} (UMD split~\cite{refcocog_umd}), using cIoU.
While GR-SSD is designed for complex reasoning queries, we conduct this experiment to examine whether its benefits come at the expense of conventional referring segmentation. We retain the same reasoner, SSD, and inference settings as in \cref{sec:experiments}, without benchmark-specific tuning, and treat each referring expression as an individual sample.

We compare with the methods of \cref{tab:reasonseg,tab:reasonsegx,tab:mmr} whose MLLM is, like ours, not trained on the full RefCOCO/+/g training splits. In particular, compared with StAR-8B, whose Stage 1 model initializes our reasoner, GR-SSD achieves comparable or better performance across all three benchmarks. It also remains competitive with other methods, matching the best result on RefCOCOg. The results suggest that our GR-SSD improves complex reasoning segmentation (\cref{tab:reasonseg,tab:reasonsegx,tab:mmr}) while retaining the referring segmentation capabilities of its underlying model.

\begin{table}[h]
  \centering
  \caption{Referring expression segmentation (cIoU) of methods whose MLLM is not trained on the full RefCOCO/+/g training splits. Values of the other methods are from their original papers. \textbf{Bold}: best; \underline{underline}: second best.}
  \label{tab:supp_refcoco}
  \footnotesize
  \setlength{\tabcolsep}{3pt}
  \providecommand{\venue}[2]{{\scriptsize\textcolor{gray}{\textit{#1'#2}}}}
  \resizebox{\linewidth}{!}{%
  \begin{tabular}{@{}llccc@{}}
    \toprule
    \multirow{2}{*}{Method} & \multirow{2}{*}{Venue} & RefCOCO & RefCOCO+ & RefCOCOg \\
    \cmidrule(lr){3-3} \cmidrule(lr){4-4} \cmidrule(l){5-5}
     & & testA & testA & test \\
    \midrule

    Seg-Zero-7B~\cite{segzero}           & \venue{arXiv}{25}   & \textbf{80.3} & 76.2 & 72.6 \\
    VisionReasoner-7B~\cite{visionreasoner} & \venue{ICLR}{26} & 78.9 & 74.9 & 71.3 \\
    Dr.~Seg~\cite{drseg}                 & \venue{CVPR}{26}    & \underline{80.2} & \textbf{76.8} & \textbf{74.2} \\
    DR$^{2}$Seg~\cite{dr2seg}            & \venue{ICML}{26}    & 79.3 & 75.4 & 73.4 \\
    DGSeg~\cite{dgseg}                   & \venue{ECCV}{26}    & \textbf{80.3} & \underline{76.4} & \underline{73.9} \\
    StAR-7B~\cite{star}                  & \venue{ECCV}{26}    & 78.6 & 74.0 & 71.0 \\
    StAR-8B~\cite{star}                  & \venue{ECCV}{26}    & 78.7 & 74.4 & 73.3 \\
    \rowcolor{gray!15}
    \textbf{Ours}                        &                     & 79.7 & 73.9 & \textbf{74.2} \\
    
    \bottomrule
  \end{tabular}%
  }
\end{table}

\subsection{Inference Time}
\label{sec:supp_time}
\Cref{tab:supp_time} reports segmentation accuracy and average
wall-clock time per query under batched inference on four NVIDIA
H200 GPUs. With the single-pass Qwen3-VL-8B reasoner held fixed,
replacing SAM~3 with SSD improves gIoU/cIoU by $2.6/2.4$ points
on ReasonSeg and $1.5/1.1$ points on ReasonSeg-X. SSD also reduces
mask prediction time by $0.02$\,s per query on both benchmarks.
With the SSD decoder held fixed, switching to our trained two-pass
reasoner increases total time per query from $0.18$ to $0.66$\,s
on ReasonSeg and from $0.17$ to $0.94$\,s on ReasonSeg-X, with
most of the additional time spent in the reasoning stage. Relative
to the single-pass Qwen3-VL-8B + SSD baseline, GR-SSD improves
gIoU by $3.6$ points and cIoU by $0.5$ points on ReasonSeg.
The gains are larger on ReasonSeg-X, reaching $7.7$ points in
gIoU and $2.7$ points in cIoU.

\begin{table}[!t]
    \centering
    \caption{Average inference time per query (seconds) on the test splits, \ie, the total time divided by the number of queries under batched inference, measured on one node with 4 NVIDIA H200 GPUs.
    Wall: wall-clock seconds, with the reasoner timed on the slowest GPU; GPU: GPU-seconds summed over the four GPUs.
    Total: reasoner plus segmentation. Model loading, data loading, and metric computation are excluded.
    Tokens: generated tokens per query (GR-SSD: scene graph + answer). Qwen3-VL-8B: the original Qwen3-VL-8B model without training.}
    \label{tab:supp_time}
    \small
    \setlength{\tabcolsep}{3pt}
    \resizebox{\linewidth}{!}{%
    \begin{tabular}{l | cc | c | cc | c | cc}
        \toprule
        \multirow{2}{*}{Method}
        & \multicolumn{2}{c|}{Reasoner} & \multirow{2}{*}{Seg.} & \multicolumn{2}{c|}{Total}
        & \multirow{2}{*}{Tokens} & \multirow{2}{*}{gIoU} & \multirow{2}{*}{cIoU} \\
        & Wall & GPU & & Wall & GPU & & & \\
        \midrule
        \multicolumn{9}{l}{\textit{ReasonSeg test (779 queries)}} \\
        Qwen3-VL-8B + SAM~3 & 0.12 & 0.39 & 0.09 & 0.21 & 0.48 & 241 & 70.9 & 70.7 \\
        Qwen3-VL-8B + SSD   & 0.12 & 0.38 & 0.07 & 0.18 & 0.45 & 241 & 73.5 & 73.1 \\
        GR-SSD (ours)       & 0.59 & 2.08 & 0.08 & 0.66 & 2.16 & 485 {\footnotesize(260 + 225)} & \textbf{77.1} & \textbf{73.6} \\
        \midrule
        \multicolumn{9}{l}{\textit{ReasonSeg-X test (773 queries)}} \\
        Qwen3-VL-8B + SAM~3 & 0.12 & 0.46 & 0.07 & 0.19 & 0.52 & 297 & 50.3 & 47.0 \\
        Qwen3-VL-8B + SSD   & 0.12 & 0.45 & 0.05 & 0.17 & 0.50 & 297 & 51.8 & 48.1 \\
        GR-SSD (ours)       & 0.89 & 3.15 & 0.06 & 0.94 & 3.21 & 690 {\footnotesize(426 + 264)} & \textbf{59.5} & \textbf{50.8} \\
        \bottomrule
    \end{tabular}%
    }
\end{table}

\section{Additional Qualitative Results}
\label{sec:supp_qualitative}

\makeatletter\setlength{\@fptop}{0pt}\setlength{\@fpbot}{0pt plus 1fil}\makeatother
\begin{figure}[!t]
  \centering
  \def\sqw{0.2445\columnwidth}
  \newcommand{\sqpan}[1]{\includegraphics[width=\sqw]{fig/appendix/ablation_examples/#1.jpg}}
  \newcommand{\sqex}[1]{\sqpan{#1_gt} & \sqpan{#1_wo_graph} & \sqpan{#1_wo_ssd} & \sqpan{#1_ours}}
  \newcommand{\sqq}[2]{\multicolumn{4}{@{}p{\dimexpr\columnwidth-1pt\relax}@{}}{\scriptsize\bfseries\hyphenpenalty=10000\exhyphenpenalty=10000 (#1)~#2}}
  \newcommand{\sqhd}{\scriptsize GT & \scriptsize w/o scene graph & \scriptsize w/o SSD & \scriptsize GR-SSD}
  \newcommand{\sqgrp}[1]{\multicolumn{4}{@{}l@{}}{\small\itshape #1}\\[-3pt] \cmidrule(r){1-4}}
  \setlength{\tabcolsep}{0.8pt}
  \begin{tabular}{@{}cccc@{}}
    \sqgrp{Scene graph: grounding target selection}
    \sqq{a}{A player on the same team as the current pitcher.} \\[-0.5pt]
    \sqex{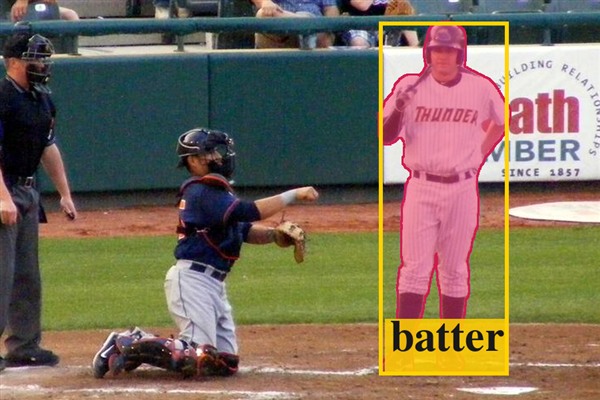} \\[-4.5pt]
    \sqhd \\[0pt]
    \sqgrp{SSD: preserving target identity and granularity}
    \sqq{b}{I want to get on the boat. Where should I board it?} \\[-0.5pt]
    \sqex{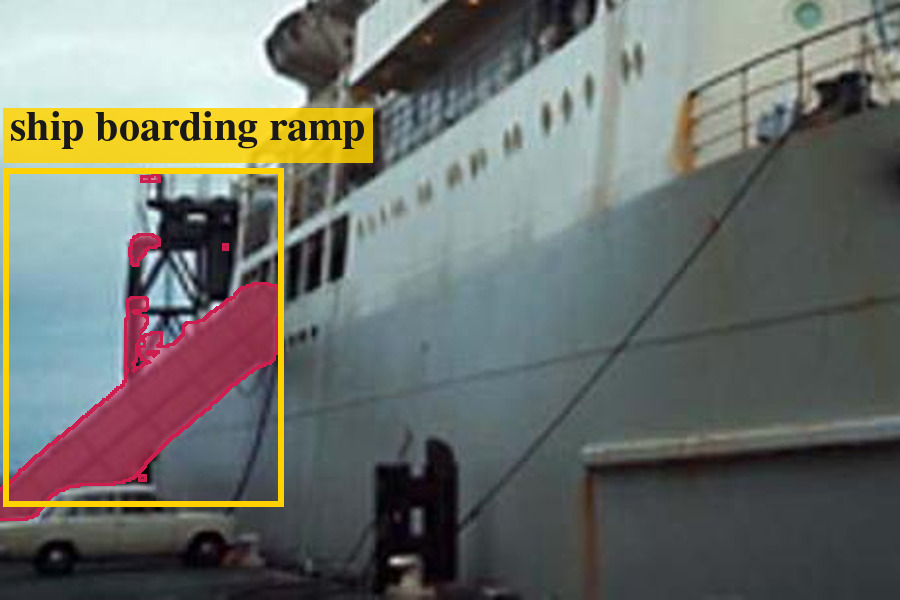} \\[-4.5pt]
    \sqhd \\[0pt]
    \sqgrp{Both: every target is grounded and preserved}
    \sqq{c}{In the picture, the family is enjoying a water activity together. What object is essential for ensuring their safety while riding on the water?} \\[-0.5pt]
    \sqex{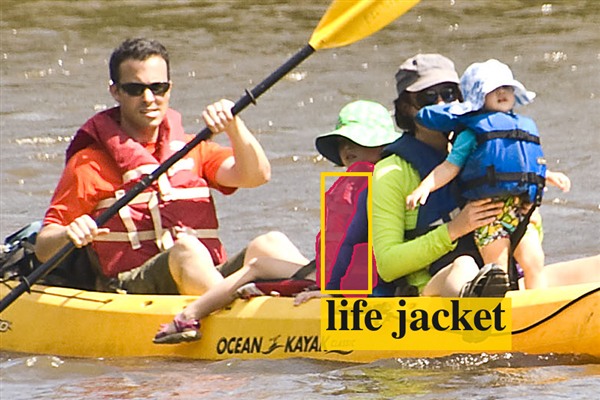} \\[-4.5pt]
    \sqhd \\
  \end{tabular}
  \caption{Additional qualitative comparison with the ablations of \cref{tab:SSD_ablation}. Each example shows ground truth (green), the reasoner trained without the scene graph + SSD, our reasoner + SAM~3 (w/o SSD), and GR-SSD. Masks in red; boxes in yellow with labels.}
  \label{fig:supp_qualitative}
\end{figure}

\paragraph{Additional qualitative comparison with ablations.}
\Cref{fig:supp_qualitative} gives three further examples in the format of
\cref{fig:qualitative}, comparing GR-SSD with the ablations of
\cref{tab:SSD_ablation}.
In (a), the reasoner without graph guidance selects the batter, whereas
the graph-guided reasoner identifies the catcher as the pitcher's teammate.
In (b), both decoders receive ``ramp'' and the same box covering the ramp
and the metal tower above it; SAM~3 also segments the tower, while SSD
isolates the ramp.
In the multi-target case (c), the reasoner without graph guidance finds
only one of the three life vests, whereas the graph-guided reasoner
localizes all three.
Given these boxes, SAM~3 misses the vest on the right, while SSD
segments all three.
Across these examples, the scene graph helps the reasoner select the
correct targets, and SSD preserves their identity and extent in the final
masks.

\begin{figure*}[p]
  \centering
  \includegraphics[width=\textwidth]{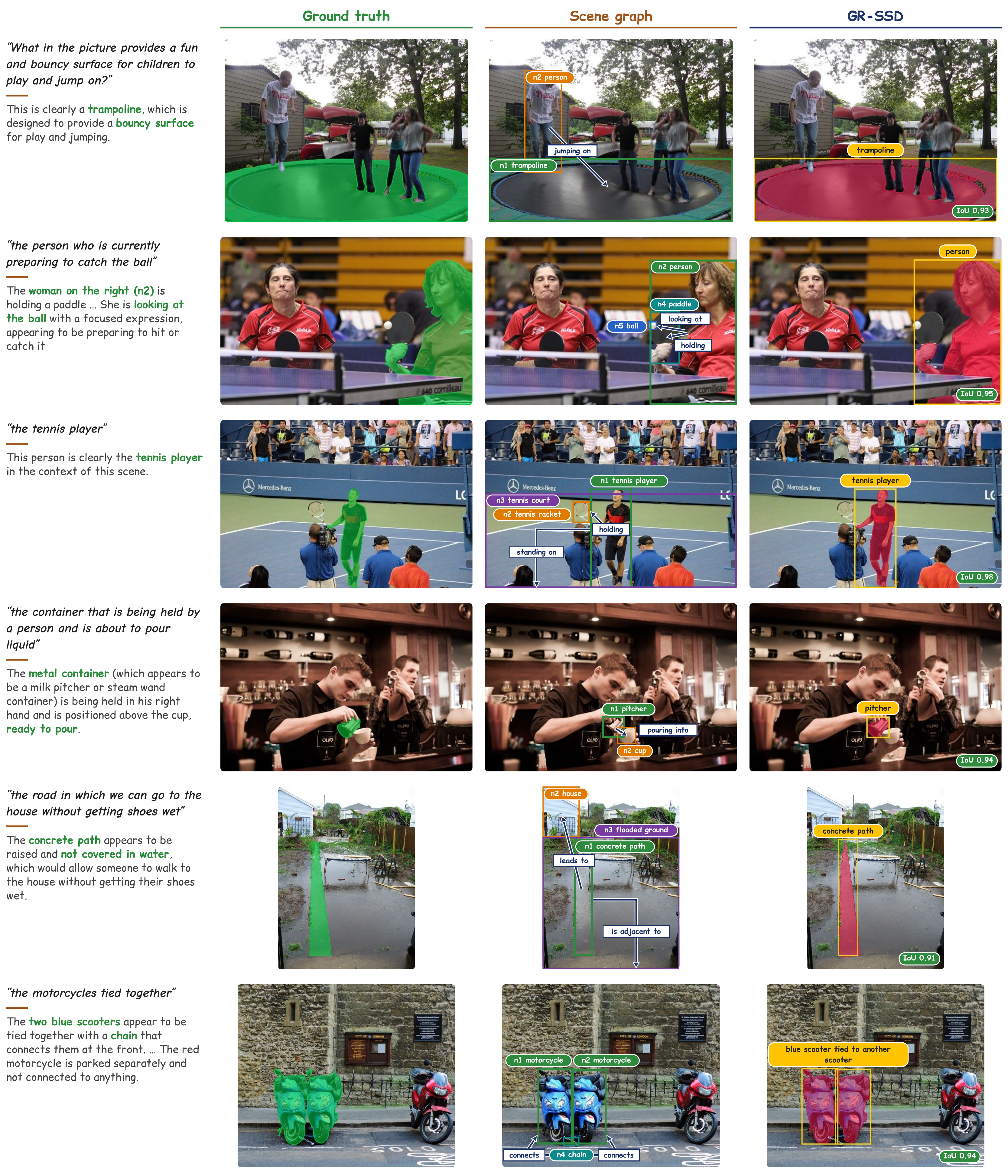}
  \caption{Qualitative results on ReasonSeg with intermediate outputs. Each row shows the query and an excerpt of the Pass~2 reasoning, the ground truth, the key nodes (rounded tags; green: selected target) and relations (square tags) of the Pass~1 scene graph, and the final mask of GR-SSD with its IoU and the box and label sent to SSD (yellow).}
  \label{fig:supp_qual_reasonseg}
\end{figure*}

\begin{figure*}[p]
  \centering
  \includegraphics[width=\textwidth]{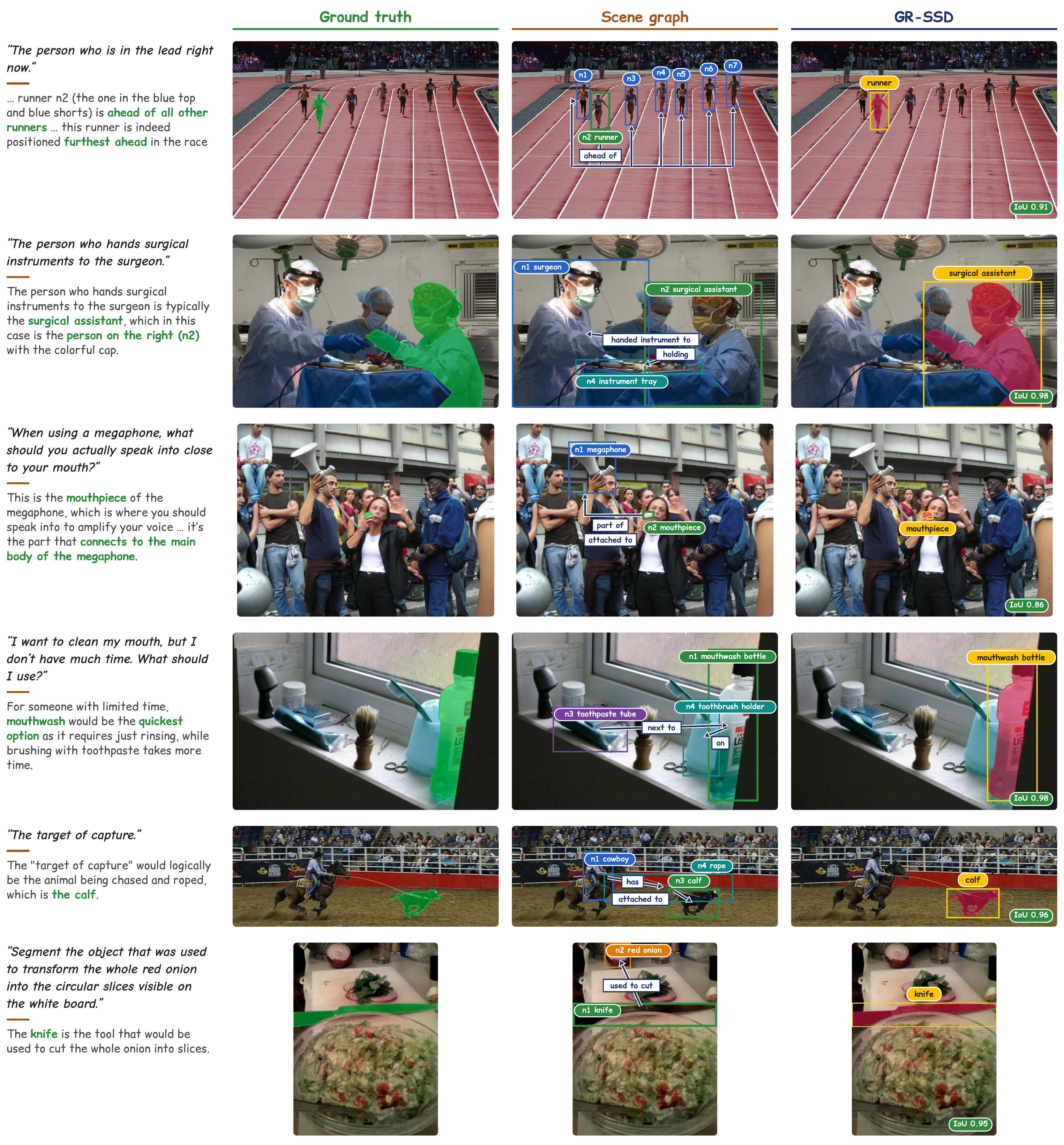}
  \caption{Qualitative results on ReasonSeg-X with intermediate outputs, in the format of \cref{fig:supp_qual_reasonseg}.}
  \label{fig:supp_qual_reasonsegx}
\end{figure*}

\paragraph{Results with intermediate outputs.}
\Cref{fig:supp_qual_reasonseg,fig:supp_qual_reasonsegx} show further
results of GR-SSD on ReasonSeg and ReasonSeg-X, respectively, with its
intermediate outputs: the scene graph from Pass~1, an excerpt of the
reasoning from Pass~2, and the mask from SSD.
On ReasonSeg (\cref{fig:supp_qual_reasonseg}), GR-SSD interprets the
query through the relations between objects; for example, it uses the
chain connecting the two blue scooters to distinguish them from the red
motorcycle.
On ReasonSeg-X (\cref{fig:supp_qual_reasonsegx}), GR-SSD also handles
queries that depend on positions and parts, such as the runner ahead of
all others in a race, or the mouthpiece attached to a megaphone.
In these examples, the scene graph exposes the relations needed to
identify the target, and SSD turns the selected box and label into an
accurate mask.

\begin{figure*}[p]
  \centering
  \includegraphics[width=\textwidth]{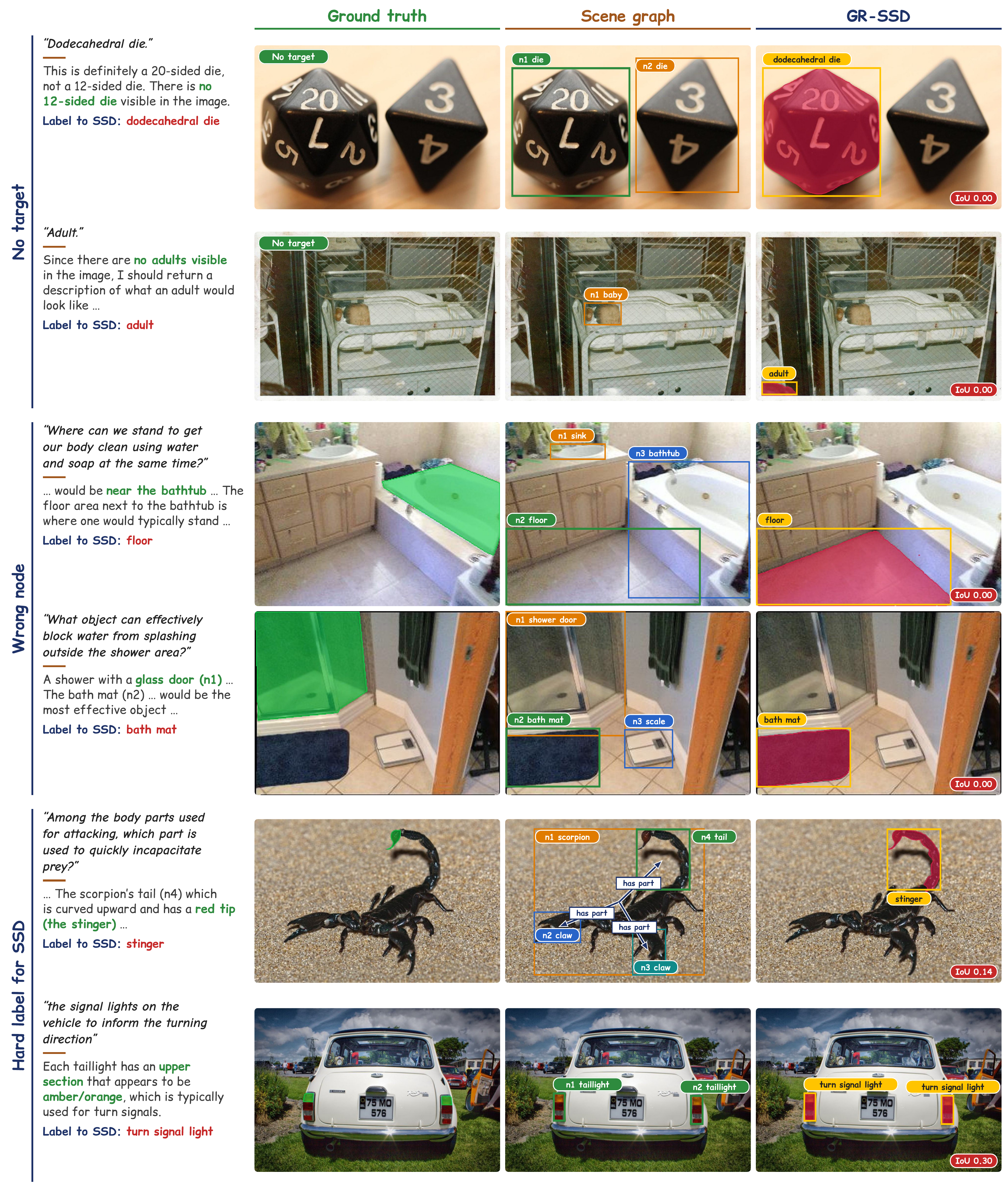}
  \caption{Failure cases of GR-SSD, grouped by the failure type on the left. The scene graph column shows all nodes (rounded tags; green: selected by Pass~2) and relations (square tags). In the GR-SSD column, yellow boxes and tags are the boxes and labels sent to SSD.}
  \label{fig:supp_failures}
\end{figure*}

\paragraph{Failure case analysis.}
\Cref{fig:supp_failures} shows three types of failure, each with a
possible fix.
\begin{itemize}
  \item \textbf{No target.}
  The Pass~2 prompt (\cref{sec:prompts}) offers no empty answer:
  when nothing matches, it asks for a whole-image box with a description
  of the target, a fallback intended for targets that are hard to
  localize.
  When the target is absent, the reasoning can state this while the
  model still outputs a box, and SSD returns a mask for it.
  Adding no-target queries to reasoner training and allowing an empty
  answer could address this.
  \item \textbf{Wrong node.}
  The scene graph can contain the correct node while Pass~2 selects a
  nearby object instead.
  When given the correct node, SSD segments the target, so the error
  lies in node selection; a verification step that checks the selected
  node against the query could help.
  \item \textbf{Hard label for SSD.}
  Even when the reasoner gives a correct label and a box that contains
  the target, SSD may fail on some labels.
  In the two examples, it segments a larger region around the target:
  the end of the tail for ``stinger'' and the whole taillight for
  ``turn signal light''.
  Instruction-aware adapters on the text encoder, as in
  SAM3-I~\cite{sam3i}, could address this.
\end{itemize}
These fixes are directions for future work that we have not evaluated.

\section{Ethics Statement}
\label{sec:supp_ethics}

Apart from the synthetic images that we render for SSD's training
(\cref{sec:supp_ssd_data}), all images and annotations we use come from public datasets: ReasonSeg~\cite{lisa},
ReasonSeg-X~\cite{star}, MMR~\cite{mmr}, RefCOCO/+/g~\cite{refcoco,refcocog}, HMPL-Instruct~\cite{sam3i}, PACO~\cite{paco}, LVIS~\cite{lvis}, and COCO~\cite{coco}.
We use them for research under their licenses, collect no new photographs, and
conduct no study with human participants.
The reference scene graphs are generated by an LLM and reviewed by the
authors; no crowd workers are involved.
Some of these images show people; our method does not identify individuals,
and we report no results on identity.
Like other reasoning segmentation methods, GR-SSD localizes objects and
people from natural-language descriptions, which could be misused, \eg, to
track individuals in surveillance footage.
It may also inherit biases of its training data and of the models it builds
on, Qwen3-VL~\cite{qwen3vl} and SAM~3~\cite{sam3}.
To mitigate these risks, we will release the code and weights for research use under the
terms of the licenses of these models and datasets, and we document failure
cases (\cref{fig:supp_failures}) so that users can judge where the method
is unreliable.

\end{document}